\documentclass[11pt,letterpaper]{yalearxiv}
\usepackage{adjustbox}
\usepackage{algorithm}
\usepackage{algorithmic}
\usepackage{multirow}

\title{A Cycle-Consistent Generative Meta Learning Model Using Limited Data for Intelligent Fault Diagnosis}
\runningtitle{CycleML-AC for Intelligent Fault Diagnosis}
\author{%
  Wenjie Liao\textsuperscript{1}\thanks{Corresponding author.}\quad
  Like Wu\textsuperscript{1}\quad
  Shihui Xu\textsuperscript{1}\quad
  Shigeru Fujimura\textsuperscript{1}\\
  \textsuperscript{1}Graduate School of Information, Production and Systems, Waseda University, Fukuoka, Japan\\
  \texttt{\{jie3040@akane, wulike@fuji\}.waseda.jp}\\
  \texttt{shxu@toki.waseda.jp, fujimura@waseda.jp}%
}

\hypersetup{
  pdftitle={A Cycle-Consistent Generative Meta Learning Model Using Limited Data for Intelligent Fault Diagnosis},
  pdfauthor={Wenjie Liao, Like Wu, Shihui Xu, Shigeru Fujimura},
  pdfkeywords={Rolling bearing, Fault diagnosis, cycle-consistent generative adversarial network, Meta learning, Limited data, Data augmentation},
  linkcolor=blue!50!black,
  citecolor=blue!50!black,
  urlcolor=blue!50!black
}

\begin{document}
\begin{abstract}
With the advancement of industrial technology, intelligent fault diagnosis methods have been increasingly adopted for condition-based maintenance (CBM). However, these methods typically rely on large-scale training datasets, while in practice, acquiring sufficient fault samples is often infeasible due to the rarity and unpredictability of fault occurrences. Therefore, this situation leads to the issue of fault diagnosis with limited data, which significantly impacts the diagnostic accuracy and reliability. To solve the mentioned problem, a novel fault diagnosis model CycleML-AC based on Cycle-GAN is proposed in this study. Within the model agnostic meta learning (MAML) framework, this method constructs multiple different training subsets based on different tasks, which can be defined as different transformation between normal samples and different fault samples. After that, the training subsets are utilized to train the base learner based on Cycle-GAN. To address the issue of insufficient learning, an auxiliary classifier has been introduced into the model as another base learner, which imposes a domain-consistent constraint on the generator. Besides, this method also introduces feature transformation to build new training and testing set. By merging the hidden features from the trained classifier, a more distinctive representation is achieved, thereby enhancing subsequent fault diagnosis. The effectiveness of the proposed method is validated on three cases for fault diagnosis purpose. The results also indicate that the proposed method outperforms other fault diagnosis methods.
\end{abstract}
\maketitle

\section{Introduction}

In recent years, industrial maintenance paradigms have progressively transitioned from corrective maintenance towards condition-based maintenance (CBM). Specifically, CBM for rotary machinery involves the timely detection of faults based on the real-time condition monitoring of equipment, followed by appropriate preventive maintenance actions \cite{min2019online}. Failures in such machinery can have significant consequences, ranging from unexpected downtime and severe disruptions of operational processes to potential human injuries or even fatalities. Therefore, developing intelligent fault diagnosis methods has become crucial to ensure the reliable and safe operation of mechanical systems \cite{nandi2005condition,shao2023improved,zhou2019evaluation}. Intelligent fault diagnosis is an advanced method that leverages vibration signal analysis to detect and diagnose faults in machinery. This approach utilizes sophisticated algorithms and machine learning techniques to interpret the data derived from machine vibrations, enabling early detection of potential issues before they escalate into serious problems \cite{gao2015survey}.

Beyond conventional intelligent fault diagnosis, a broad spectrum of data-driven approaches has been developed to address complex industrial challenges. For instance, the deep adversarial capsule network (DACN) introduces multidomain generalization to decouple compound faults and enhance adaptability across varying conditions \cite{huang2020deep}. Self-supervised graph feature enhancement with scale attention (EG-SAGCN) leverages negative-sample-free contrastive learning and multi-scale graph convolution to enrich fault representations \cite{zhang2025self}. To handle nonstationary vibration signals, the domain-constrained cascadic multireceptive learning network (DC-CMLN) extracts multilevel features and aligns labels for robust diagnosis under fluctuating environments \cite{xu2025domain}. In addition, the sensor-aware capsule network (SACN) integrates multisensory fusion and uncertainty quantification for reliable remaining useful life prediction \cite{li2024sensor}. These representative methods exemplify the breadth and potential of data-driven intelligent fault diagnosis in industrial applications.

During the training process of intelligent data-driven fault diagnosis, acquiring extensive and representative historical fault datasets is crucial to achieve accurate identification of machinery faults. However, in practical industrial scenarios, establishing such ideal datasets is inherently challenging due to several constraints, collectively referred to as limited data conditions \cite{qian2019novel}. Specifically, limited data conditions imply that only a small number of fault samples (often fewer than 10 samples per fault class) are typically available for training intelligent diagnosis models \cite{zhang2022intelligent}. This scarcity arises primarily due to: (1) the inherent infrequency of bearing faults, which severely limits the availability of representative failure data; (2) the high costs and risks associated with deliberately inducing faults for data collection purposes, as fault injection experiments may endanger personnel and machinery; and (3) the significant human labor and expenses required to effectively label and manage operational fault data \cite{dixit2021intelligent}. Under such limited data conditions, directly training diagnosis models can result in poor generalization performance and reduced fault detection accuracy \cite{lei2020applications}. Furthermore, when transferring diagnostic knowledge between different operational domains known as cross-domain learning, this issue also exists. This scenario is characterized by having substantially fewer labeled samples in the target domain compared to the source domain—often only a handful of samples per fault type. These domain discrepancies significantly degrade the model’s predictive reliability when directly transferring knowledge learned from the source domain to the target domain \cite{hoang2019bearing}. 

Addressing the challenge of developing an effective fault diagnosis framework under the constraint of small samples is a prominent issue in the field. Extensive research has been conducted to overcome the scarcity of fault data, with various methodologies proposed in the literature \cite{hu2018imbalance,jia2018deep,mao2017online}. The primary strategies to tackle this issue can be categorized into two approaches: data-centric and algorithm-centric. For data-centric approaches, a widely adopted strategy is the oversampling of minority classes. This method is instrumental in balancing the dataset by augmenting the underrepresented classes with additional samples. Moreover, the Synthetic Minority Oversampling Technique (SMOTE), proposed by Chawla and colleagues \cite{chawla2002smote}, further refines this approach. SMOTE ingeniously generates new, synthetic sample points. However, it's important to note that SMOTE's neighbor-selection method can introduce significant noise, potentially leading to over-generalization in classification models. In response to these limitations, Calleja et al. \cite{de2007distance} proposed an advanced variant known as D-SMOTE. This technique mitigates the noise issue by generating synthetic samples based on the average values of the closest neighboring samples, thereby enhancing the quality of the oversampled data. From the algorithm perspective, novel classification ideas and enhancements to traditional algorithms are being investigated to address the data limitation challenge. A noteworthy contribution in this field is the Weighted Fisher Linear Discriminant Model (WFLD), put forth by Xie and Qiu \cite{xie2006fisher}. Additionally, Chen et al. \cite{chen2005pruning} explored the concept of reducing support vectors in classification models. Their approach uniquely improves the accuracy for minority classes by tactically reducing the classification accuracy of the predominant class.

Recently, data augmentation-based methods represented by generative models have been deeply explored and shown excellent results. The primary generative models include Variational Auto-Encoders (VAE), Autoregressive models, and Generative Adversarial Networks (GAN). These models have been widely explored in the domain of deep learning for their capability to generate new, synthetic samples that are closed to the input data. Specifically, GANs architectures \cite{goodfellow2014generative} have gained significant traction in deep learning, particularly within the domain of image vision, renowned for generating lifelike images. Through the ongoing adversarial interaction between the generator and discriminator, GANs can learn the historical data distribution and then generate new data, which share the feature space of original ones. Consequently, GANs offer a viable solution for fault diagnosis through sample generation. The first practice was explored by Spyridon and Boutalis \cite{spyridon2018generative}, who introduced an unsupervised fault detection framework centered around GAN. In response to the issue of fault diagnosis in bearings with imbalanced dataset, Xie and colleagues \cite{xie2018imbalanced} introduced DCGAN to create supplementary signals for the less-represented categories. Additionally, Zhenxiang Li and colleagues \cite{li2020novel} introduced an innovative approach named auxiliary classifier WGAN with gradient penalty (ACWGAN-GP), which can produce high-caliber signals to enhance the raw dataset.

Although the above-mentioned GAN-based methods have demonstrated significant performance improvements in fault diagnosis, their inherent limitations cannot be ignored. Firstly, these GANs based methods only utilize fault samples for model training, potentially limited the model’s ability to discern the differences between normal and fault domain. Motivated by this, a cycle-consistent network is opted to realize transfer learning between healthy state and fault state in this study. Besides, GAN performance is heavily reliant on abundant and representative training samples; with limited data, GANs are prone to mode collapse, leading to low-quality generated samples that closely replicate existing data but offer limited new fault information \cite{gulrajani2017improved,ren2023systematic}. Such drawbacks restrict GAN’s effectiveness under scenarios of scarce fault samples. To overcome these issues, recent studies have begun exploring Model-Agnostic Meta-Learning (MAML) \cite{finn2017model} approaches in fault diagnosis. MAML, an optimization-based meta-learning strategy, has demonstrated strong potential in enabling rapid adaptation with small samples. For example, Chang et al. \cite{chang2020intelligent} developed a fault diagnosis framework for bearings in satellite communication antennas using a meta-learning module based on relation networks, effectively achieving high classification accuracy with very few samples. Additionally, Dixit et al. \cite{dixit2021intelligent} integrated MAML with a conditional auxiliary classifier GAN to address the imbalanced data issue in rotary machinery fault diagnosis, validating its feasibility in engineering contexts with scarce data. Considering the effectiveness of MAML in few-shot cross-domain learning, this research aims to design a MAML fault diagnosis model with limited training samples.

\textit{Contributions:} Inspired from above, in this research, we propose a novel intelligent fault diagnosis method with scarce data based on Cycle-GAN: cycle-consistent generative meta learning model coupled with auxiliary classifier (CycleML-AC). The advantage of using Cycle-GAN over other GANs is that it not only learns the data distribution of fault samples but also that of normal samples. In the proposed model, the Cycle-GAN implements the transformation between different domains of sample data. This transformation allows the generated samples to not only possess the characteristics of fault domains but also retain the basic distribution of healthy state. Within CycleML-AC, Cycle-GAN is the algorithm utilized by the base learners in MAML, in which multiple different training subsets are constructed based on distinct tasks, where a unique task involves transferring samples from the normal class to a specific fault class. Additionally, to address the issue of insufficient learning by other fault diagnosis models following data augmentation, an auxiliary classifier is introduced as a base learner within the MAML framework. Furthermore, the output from the trained classifier’s hidden layer is extracted and combined with the generated fault data, thus enhancing the attribute representations in the resulting features. The key contributions of this study are summarized as follows.
\begin{enumerate}
    \item A meta learning fault diagnosis model based on Cycle-GAN is proposed to address the issue of limited fault samples in training set. Additionally, it can be considered a novel fault diagnosis method with data augmentation for rotary machine with scarce data.

    \item To generate fault samples that closely align with the specific target domain, an auxiliary classifier has been introduced into the MAML framework as another base learner, which imposes a domain-consistent constraint on the generator. Besides, the feature transformation operation makes generated features more discriminative before fault diagnosis.

    \item To ensure the practical engineering significance of this paper, the proposed method is validated on three cases and fault diagnosis with different augmented size are executed. The experimental results have showed the effectiveness of proposed method and its superiority among other state-of-the-art methods.
\end{enumerate}

The structure of this article unfolds as follows: Part II delves into the relevant background. Part III clarifies the proposed approach. Experimental studies using the proposed approach are recorded in Part IV. Part V offers a conclusion of the entire study and sheds light on potential future directions.

\begin{figure}
  \centering
  \includegraphics[width=0.64\linewidth]{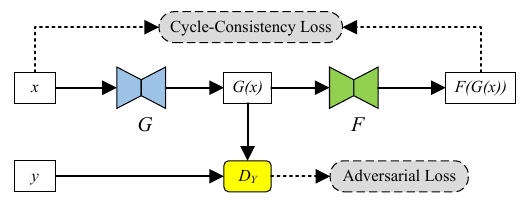}
  \caption{Half architecture of Cycle-GAN}
  \label{fig:cycle-gan}
\end{figure}

\section{Related Theory}

\subsection{Model Agnostic Meta Learning}

Meta learning, fundamentally, aims to enable models to rapidly adapt to new tasks with minimal training. This concept was innovatively advanced by Finn et al. \cite{finn2017model} through the introduction of an optimization-based algorithm known as Model-Agnostic Meta-Learning (MAML). The versatility of MAML lies in its applicability to any network trainable via gradient descent, hence its description as 'model-agnostic'. The core of MAML lies in training a model on a variety of tasks in a way that enables it to acquire the capability to tackle novel tasks efficiently using a limited amount of training data. Here we consider a simple feedforward neural network \( f \) characterized by parameters \( \theta \) tasked with learning classification as an instance. Traditionally, the training process for \( f \) is depicted as \( f_{\theta}(x) \rightarrow y \), where \( x \) is drawn from the probability distribution \( P_{\text{data}} \). The learning of \( \theta \) involves applying gradient-based optimization, where the loss is calculated and \( \theta \) is iteratively updated according to the gradient.

In the context of MAML, this learning paradigm shifts. Here, learning is articulated as \( f_{\theta^{\prime}}(D_{\textit{meta-train}}, x) \rightarrow y \), where \( \theta' \) is optimized utilizing the MAML framework and \( D_{\textit{meta-train}} \) represents a subset of the training dataset that includes a range of related tasks. Each task within this subset is structured into two distinct data groups: the support set \( S \) and the query set \( Q \). Both \( S \) and \( Q \) contains \( k \) samples from each class, aligning with the 'few-shot learning' framework. The network is then trained on these tasks. For any given task \( T_n \), initial training utilizes samples from \( S \) for local adaptation of \( \theta \). This process is known as the local gradient update, where \( \theta' \) is learned and can be characterized as:

\begin{equation}
\theta'_n = \theta - \alpha \nabla_{\theta} L_{T_n}(f_{\theta})
\end{equation}

\noindent where \( \alpha \) denotes the learning rate and \( L_{T_n}(f_{\theta}) \) represents the loss for task \( T_n \), calculated over \( k \) samples in \( S \) set by network \( f_{\theta} \). Once initializing \( f \) with \( \theta'_n \), the final \( \theta \) is determined by aggregating the losses over \( k \) samples from \( Q \) set. This step is known as the global gradient update and can be expressed as:

\begin{equation}
\theta = \theta - \beta \nabla_{\theta}\sum_{T_n \sim p(T)}L_{T_n}(f_{\theta'_n})
\end{equation}

\noindent where \( \beta \) represents the learning rate, \( p(T) \) denotes the task distribution, and \( L_{T_n}(f_{\theta'_n}) \) represents the loss for task \( T_n \) computed by network \( f_{\theta'_n} \). In the above formulas, the update of the parameter set \( \theta \) is contingent on \( \theta'_n \), which is locally updated parameters for each task \( T_n \). For each meta-training task, the support set is used for task-specific inner-loop adaptation, whereas the query set is used to compute the outer-loop meta-objective for updating the shared initialization.

\subsection{Generative Adversarial Network}

Inspired by principles from game theory, Ian Goodfellow and colleagues \cite{goodfellow2014generative} innovatively introduced the concept of Generative Adversarial Networks (GANs) in 2014. A GAN comprises two distinct neural networks: the Generator (\(G\)) and the Discriminator (\(D\)). The Generator aims to learn the data distribution of real-world samples and generate new samples that closely mimic this distribution. Its goal is to produce outputs so convincing that the Discriminator, tasked with evaluating inputs, cannot reliably differentiate between original and synthesized samples. In opposition, the Discriminator learns to discern the nuances distinguishing real data from the Generator's creations. This dynamic sets up a competitive game-like scenario, drawing from zero-sum game theory. During training, both the Generator and Discriminator iteratively improve their strategies in a bid to outperform each other, ideally converging to a Nash equilibrium.

As a variant of GAN, the Cycle-consistent Generative Adversarial Network (Cycle-GAN) serves as a powerful mechanism for image transformation. It is distinguished by a cycle-consistency objective function, which enables the model to effortlessly convert images from a source domain to a target domain without the necessity for paired data sets. Essentially, Cycle-GAN consists of a recurrent network made up of two mirror-symmetric GANs, each equipped with its distinct generator and discriminator. There are unpaired datasets in two domains, source domain \( X: x \in X \), and target domain \( Y: y \in Y \). In beginning, the generator \( G \) transfers the sample \( x \) into \( G(x) \) in \( Y \) domain from source domain \( X \); next, the discriminator \( D_Y \) differentiates whether the input sample is real or generated by the Generator; ultimately, the generator \( F \) transfers \( G(x) \) return to sample \( F(G(x)) \) to domain \( X \). The mentioned process of the half Cycle-GAN is illustrated in \textbf{Fig.~\ref{fig:cycle-gan}}. The adversarial loss of \( G \) and \( D_Y \) is formulated as follows:

\begin{equation}
\begin{aligned}
L_{\mathrm{adv}}(G, D_Y)
= {} & \mathbb{E}_{y \sim p_{\text{data}}(y)}
      \big[ \log D_Y(y) \big] \\
    & + \mathbb{E}_{x \sim p_{\text{data}}(x)}
      \big[ \log\big(1 - D_Y(G(x))\big) \big]
\end{aligned}
\end{equation}

\noindent where \( D_Y(y) \) denotes the likelihood that \( y \) originates from the target domain \( Y \), \( \mathbb{E}_{y \sim p_{\text{data}}(y)} \) is the expectation of \( y \) in data distribution \( p_{\text{data}}(y) \), and \( \mathbb{E}_{x \sim p_{\text{data}}(x)} \) is the expectation of \( x \) from the data distribution \( p_{\text{data}}(x) \).

However, in prior research, notably \cite{zhu2017unpaired} and \cite{tzeng2017adversarial}, it was observed that relying solely on adversarial losses doesn't guarantee the successful transformation of an input from the source domain to the target output, because all the samples of \( X \) could be transferred to the identical sample in \( Y \). So, the cycle-consistency loss is imported on the condition of \( F(G(x)) \approx x \), shown as below:

\begin{equation}
L_{\text{cyc}}(G, F)
= \mathbb{E}_{x \sim p_{\text{data}}(x)}
\left[ \left\| F(G(x)) - x \right\|_{1} \right]
\end{equation}

\noindent where \( \| \cdot \|_{1} \) represents L1 norm. The described process is the transformation from source domain \( X \) to target domain \( Y \). The another transferring from \( Y \) to \( X \) is the reverse process of the forward translation.

\section{Proposed Method}

This paper introduces a fault diagnosis approach designed to address the challenge of limited fault data, enhancing both the accuracy and stability of the fault diagnosis model. The proposed CycleML-AC is structured into several distinct stages. Firstly, the training set will be divided into \(N\) training subset for different task and each task within this subset is structured into two distinct data groups: the support set \(S\) and the query set \(Q\). Secondly, these subsets are employed to train Cycle-GAN and an auxiliary classifier. Within the proposed meta-training framework, the Cycle-GAN and the auxiliary classifier function as two complementary base learners. Specifically, the Cycle-GAN is responsible for capturing the feature distribution of fault data and generating new samples for limited fault types, while the auxiliary classifier constrains the generative process to ensure that the synthesized samples are closely aligned with the target domain. Prior to fault diagnosis, the collaboration between these two base learners further facilitates the generation of more distinctive fault feature representations through feature transformation, thereby enhancing the robustness and discriminative ability of the learned features. After model training, the quality evaluation on the generated samples is conducted from two aspects. Subsequently, the trained auxiliary classifier is used to extract hidden representations from the augmented training samples and the test samples. These representations are concatenated with their corresponding original features to construct the transformed training and test sets. The transformed training set is then used to train a downstream SVM, RF, or MLP classifier, which predicts the labels of the transformed test samples. A schematic representation of CycleML-AC can be found in Fig.~\ref{fig:flowchart}. 

\subsection{Problem Formulation}

We have a dataset \(DS = (DS_{tr},DS_{te})\) where \(DS_{tr}\) is for training and \(DS_{te}\) is for testing. Both \(DS_{tr}\) and \(DS_{te}\) consist of samples data from healthy and faulty domains. These samples can be described as \((x^{h}_{i},y^{h}_{i})^{N}_{i=1}\) and \((x^{f}_{i},y^{f}_{i})^{M}_{i=1}\) respectively. However, the primary challenge lies in the fact that the size of \(M\) is extremely small for the faulty domain. The question arises on the way to build a trustworthy fault diagnosis model when merely a few of faulty signals are available. To address this concern, the training size of \((x^{f}_{i},y^{f}_{i})^{M}_{i=1}\) is expanded by supplementing it with a synthetic dataset, \((x^{g}_{i},y^{g}_{i})^{K}_{i=1}\). This enhanced dataset is referred as \(DS_{aug}\). To generate \((x^{g}_{i},y^{g}_{i})^{K}_{i=1}\) and execute accurate diagnosis on the condition of limited fault data, a novel diagnosis model CycleML-AC has been developed.

For meta-training, each fault class defines one task. In task $T_i$, healthy samples form the source domain and samples from fault class $i$ form the target domain. The support and query sets follow this classwise structure. This design avoids mixing different fault targets within one task and allows the meta-update to learn parameters shared across fault-specific transformations. The pooled-task and random-pair alternatives are evaluated in \textbf{Table~\ref{tab:e2_ablation}}.

\subsection{Data Preprocessing}

Following the collection of time-domain vibration signals from industrial environments, the data undergo a two-step transformation process. Initially, the original data will be truncated by sliding window sampling, resulting in n equally-sized segments of signals. Subsequently, to capitalize on the more distinct characteristics present in frequency domain signals, Fourier transform (FFT) is applied on the time-domain signals, obtaining frequency domain signals. Next, the data were normalized, and split into two sets: training set \(DS_{tr}\) and testing set \(DS_{te}\). Finally, training samples in \(DS_{tr}\) will be divided into samples from source domain \(DS_{tr}^{s}\) and samples from target domain \(DS_{tr}^{t}\).

\begin{figure}
  \centering
  \includegraphics[width=\textwidth]{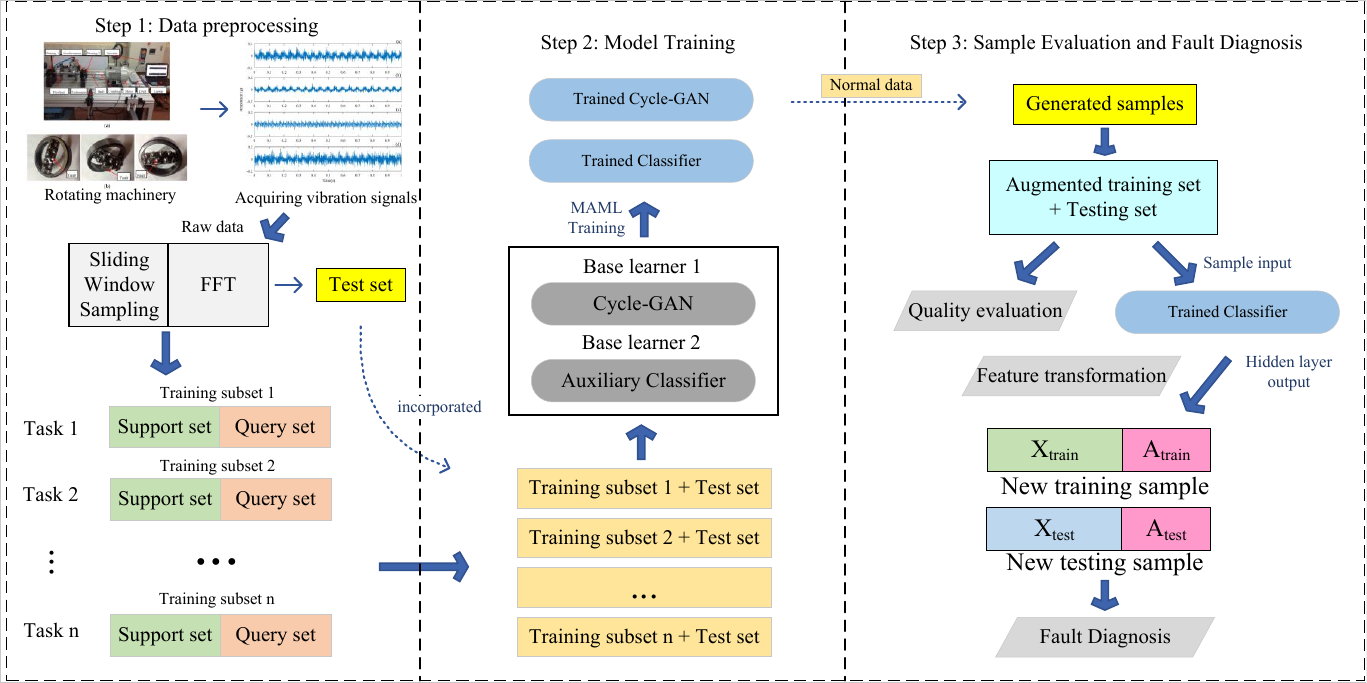}
  \caption{Flowchart of proposed methodology}
  \label{fig:flowchart}
\end{figure}

As described in Section 2.1, MAML learns across a distribution of task \(T\). For the generative network, the task is defined as the generation of synthetic samples through the learning of distributions from a limited number of examples. In this study, a variety of tasks are selected for sampling, and training batches are organized from \(DS_{tr}^{t}\) as illustrated in \textbf{Fig.~\ref{fig:flowchart}}. Then, the samples of each task are structured into two distinct data groups: support set \(S\) and query set \(Q\).

\subsection{Model Training}

\begin{figure}
  \centering
  \includegraphics[width=0.64\linewidth]{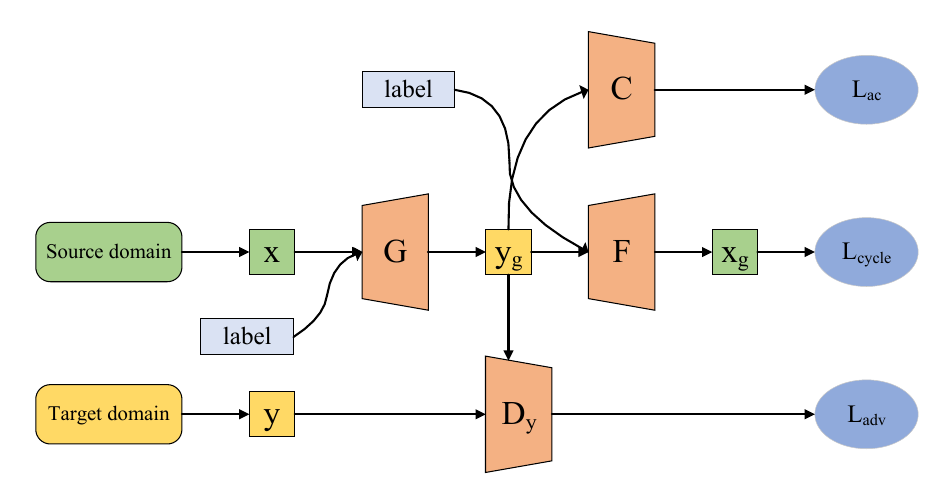}
  \caption{Half framework of proposed model}
  \label{fig:cycleml-ac}
\end{figure}

\paragraph{Overall Architecture and Objective Functions:}

This study aims to develop a Cycle-GAN based model to address the few-shot fault diagnosis of bearing. Like Cycle-GAN, the networks of CycleML-AC also consist of two generators (\(G\) and \(F\)) and two discriminators (\(D_{x}\) and \(D_{y}\)). \(G\) is responsible for transferring samples to the target domain from the source domain, while \(F\) does the opposite, converting samples from the target domain to the source domain. Here, the source domain pertains to the domain of normal samples, whereas the target domain encompasses samples of minority faulty classes. \(D_{x}\) and \(D_{y}\) respectively differentiate the authenticity of normal and faulty samples. It is noteworthy that an auxiliary classifier is incorporated into the framework, allowing the model to better capture the marginal probability distributions of all classes and thereby generate higher-quality samples. Furthermore, to mitigate issues such as mode collapse and vanishing gradients, the model adopts the Wasserstein distance \cite{tzeng2017adversarial} and gradient penalty \cite{li2017alice}, which provide more stable training dynamics and improve the reliability of the generative process. 

The CycleML-AC comprises two mirror-symmetric GANs, and we'll illustrate how it works using one of them as an example. The structure of half of the model is illustrated in \textbf{Fig.~\ref{fig:cycleml-ac}}. In the beginning of the training, the sample \(x\) from source domain \(S\) is input into generator \(G\), accompanied by the label vector. This process facilitates the generation of the fault sample \(y_{g}\) in the target domain \(T\). Then, the generated sample \(y_{g}\) will be fed into discriminator \(D_{y}\) together with its corresponding label to output a validity. Also, the real sample $y$ from target domain $T$ is input into $D_y$. The optimization function for the discriminator $D_y$ has the following form:

\begin{equation}
\begin{split}
\min_{D_y} L_{WGAN}^{D_y} = &\ E_{x \sim P_S} [D_y(G(x, l_y), l_y)] - \\
&\ E_{y \sim P_T} [D_y(y, l_y)] + \\
&\lambda E_{\hat{s} \sim P_{\hat{s}}} \left[ \left( \left\| \nabla_{\hat{s}} \left( D(\hat{s}, l_y) \right) \right\|_2 - 1 \right)^2 \right]
\end{split}
\end{equation}

\noindent where $P_S$ and $P_T$ are the real data distribution for source domain and target domain. $l_y$ denotes the label vector of target domain and $\hat{s}$ is a random sample that lies between the real sample $y$ and generated sample $G(x, l_y)$ typically computed as:

\begin{equation}
\hat{s} = \varepsilon y + (1 - \varepsilon)G(x, l_y)
\end{equation}

\noindent where $\varepsilon$ is a random value in $[0,1]$. $\nabla_{\hat{s}} (D(\hat{s}, l_y))$ denotes the gradient of the output of discriminator with respect to $\hat{s}$ and $\| \cdot \|_2$ represents L2 norm. $\lambda$ is the weight factor to regulate the impact of gradient penalty.

\begin{table}[t]
\centering
\caption{NETWORK PARAMETERS OF CYCLEML-AC}
\label{tab:architecture}
\begin{tabular}{llll}
\hline
\textbf{Layer} & \textbf{Parameter name} & \textbf{Parameter size} & \textbf{stride} \\
\hline
\multicolumn{4}{l}{\textbf{Generator}} \\
Input\_1 & Input units & 512 & --- \\
Input\_2 & Input units & 1 & --- \\
Reshape & Output units & $32 \times 16 \times 1$ & --- \\
Conv1+ReLU+BN & Filter kernel & $5 \times 5 \times 32$ & 2 \\
Conv2+ReLU+BN & Filter kernel & $5 \times 5 \times 64$ & 2 \\
Conv3+ReLU+BN & Filter kernel & $5 \times 5 \times 128$ & 2 \\
Conv4+ReLU+BN & Filter kernel & $5 \times 5 \times 256$ & 2 \\
Upsampling2D & Size & (2,2) & --- \\
Deconv1+ReLU+BN & Filter kernel & $5 \times 5 \times 128$ & 1 \\
Deconv2+ReLU+BN & Filter kernel & $5 \times 5 \times 64$ & 1 \\
Deconv3+ReLU+BN & Filter kernel & $5 \times 5 \times 32$ & 1 \\
Deconv4+ReLU+BN & Filter kernel & $5 \times 5 \times 1$ & 1 \\
FC1 & Output units & 512 & --- \\
\multicolumn{4}{l}{\textbf{Discriminator}} \\
Input\_1 & Input units & 512 & --- \\
Input\_2 & Input units & 1 & --- \\
Reshape & Output units & $32 \times 16 \times 1$ & --- \\
Conv1+ReLU+Dropout & Filter kernel & $5 \times 5 \times 32$ & 2 \\
Conv2+ReLU+BN+Dropout & Filter kernel & $5 \times 5 \times 64$ & 2 \\
Conv3+ReLU+BN+Dropout & Filter kernel & $5 \times 5 \times 128$ & 2 \\
Conv4+ReLU+Dropout & Filter kernel & $5 \times 5 \times 256$ & 2 \\
FC1 & Output units & 1 & --- \\
\multicolumn{4}{l}{\textbf{Auxiliary Classifier}} \\
Input\_1 & Input units & 512 & --- \\
Reshape & Output units & $512 \times 1$ & --- \\
Conv1+ReLU+BN+Max1D & Filter kernel & $16 \times 16$ & 4 \\
Conv2+ReLU+BN+Max1D & Filter kernel & $3 \times 32$ & 1 \\
Conv3+ReLU+BN+Max1D & Filter kernel & $3 \times 64$ & 1 \\
Conv4+ReLU+BN+Max1D & Filter kernel & $3 \times 64$ & 1 \\
Conv5+ReLU+BN+Max1D & Filter kernel & $3 \times 64$ & 1 \\
FC1 & Output units & 100 & --- \\
FC2 & Output units & 1 & --- \\
\hline
\end{tabular}
\end{table}

For the generator, the adversarial loss is determined based on the discriminator's assessment of validity. The loss function is defined by the following equation:

\begin{equation}
\min_{G} L_{adv} = -E_{x \sim P_S} [D_y(G(x, l_y), l_y)]
\end{equation}

To enhance the domain consistency of generated samples, an auxiliary classifier is introduced in CycleML-AC. The auxiliary classifier utilizes a 1-D CNN architecture designed specifically for classification tasks, with fault samples as the input. Its primary objective is to predict the corresponding label for each sample. In the proposed model, the generated samples are fed into the classifier, and the classifier outputs the predicted labels. The associated loss function is formulated as follows:

\begin{equation}
\min_{G} L_{ac} = \frac{1}{N} \sum_{i=0}^{N} \Delta(C(G(x, l_i), \theta_c), l_i)
\end{equation}

\noindent where $\Delta$ represents the loss incurred from the difference between the predicted value $C(G(x, l_i), \theta_c)$ and the true label $l_i$. The loss from the auxiliary classifier imposes a domain-consistent constraint on the generator, compelling it to produce samples that closely align with the specific target domain.

To reduce redundancy in the final hidden layer $a_i$ of the classifier and promote effective feature transformation in the next step, the dependency between input generated samples $x_i$ and the hidden representation $a_i$ is constrained from an information-theoretic viewpoint. Specifically, the mutual information between $x_i$ and $a_i$ is maintained below a predefined threshold $b_u$, as depicted in equation (9). This constraint effectively mitigates redundant feature content from $x_i$ in the hidden layer representation $a_i$ \cite{tishby2015deep}.

\begin{equation}
I(x_i; a_i) < b_u
\end{equation}

\begin{algorithm}[htbp]
\caption{Training Strategy in Proposed Model}
\label{alg:training}
\begin{algorithmic}[1]
\REQUIRE Meta training set, Support Set, Query Set.
\STATE Initialize the networks $G, F, D_x, D_y$ and $C$ with parameters $\theta_G, \theta_F, \theta_{D_x}, \theta_{D_y}$ and $\theta_C$ respectively
\STATE Sample a set of tasks from $DS_{tr}^t$ where each task $T_n = (x_n^S, y_n^S, x_n^Q, y_n^Q)$
\WHILE{not converged}
    \FOR{each task $T_n$ in batch}
        \STATE Sample $x_s^n, y_s^n$ from $DS_{tr}^s$ and sample $x_n^S, y_n^S$ from $S$ set
        \STATE Train CycleML-AC and estimate the total loss for network $D_x, D_y$
        \STATE Calculate the gradient of each $\nabla_{D_x}, \nabla_{D_y}$
        \STATE Determine the adjusted network parameters using a gradient ascent step for $D_x, D_y$
        \STATE $\theta'^n_D = \theta - \alpha_1 \nabla_{\theta_D} L_{(x_n^S, y_n^S) \sim T_n}^D(\theta_D)$
    \ENDFOR
    \STATE Sample $x_s^n, y_s^n$ from $DS_{tr}^s$ and sample $x_n^Q, y_n^Q$ from $Q$ set
    \STATE Update the parameters $\theta_{D_x}, \theta_{D_y}$ of network $D_x, D_y$ using the adapted network parameters
    \STATE $\theta_D = \theta_D - \beta_1 * \frac{1}{n} \nabla_{\theta'^n_D} \sum_{(x_n^Q, y_n^Q) \sim T_n} L^D(\theta'^n_D)$
    \FOR{each task $T_n$ in batch}
        \STATE Sample $x_s^n, y_s^n$ from $DS_{tr}^s$ and sample $x_n^S, y_n^S$ from $S$ set
        \STATE Estimate the total loss for network $G, F$, and estimate the gradient of each $\nabla_G, \nabla_F$
        \STATE Determine the adjusted network parameters using a gradient ascent step for $G, F$
    \ENDFOR
    \STATE Update the parameters $\theta_G, \theta_F$ as same as the process for $D_x, D_y$
    \STATE For $G$: $\theta_G = \theta_G - \beta_2 * \frac{1}{n} \nabla_{\theta'^n_G} \sum_{(x_n^Q, y_n^Q) \sim T_n} L^G(\theta'^n_G)$
    \FOR{each task $T_{n_c}$ in batch}
        \STATE Sample $x_{n_c}^S, y_{n_c}^S$ from $DS_{tr}^t$
        \STATE Estimate the total loss for network $C$ and compute the gradient for each $\nabla_C$
        \STATE Determine the adjusted network parameters using a gradient ascent step for $C$
    \ENDFOR
    \STATE Update the parameter $\theta_C$ as same as $G$
    \STATE For $C$: $\theta_C = \theta_C - \beta_3 * \frac{1}{n_c} \nabla_{\theta'^{n_c}_C} \sum_{(x_{n_c}^Q, y_{n_c}^Q) \sim T_{n_c}} L^C(\theta'^{n_c}_{C})$
\ENDWHILE
\end{algorithmic}
\end{algorithm}

To simplify the computation of mutual information, we adopt the approach proposed by Alemi et al. \cite{alemi2016deep}, employing a variational upper bound as a substitute:

\begin{equation}
I(x_i; a_i) \leq \mathbb{E}_{p(x)}[D_{KL}[p_M(a_i|x_i)||r(a_i)]] < b_u
\end{equation}

In this expression, $r(a_i)$ denotes the variational approximation of the marginal distribution of $a_i$, while $p_M(a_i|x_i)$ represents the conditional distribution of $a_i$ given the fault sample $x_i$. By applying the Lagrange multiplier method, equation (11) can be converted into an unconstrained optimization problem. Consequently, the classifier's objective function with information bottleneck is formulated as follows:

\begin{equation}
\begin{split}
\mathcal{L}_{CIB} &= \mathcal{L}_{ac}
+ \lambda \{ \mathbb{E}_{p(x)} [D_{KL}[p_M(a_i|G(x, l_i))||r(a_i)]] - b_u \}
\end{split}
\end{equation}

Meanwhile, the generated sample $G(x, l_y)$ is subsequently fed into the reverse generator $F$ to undergo an inverse transformation back to the source domain. This restoration process yields $F(G(x, l_y), l_x)$, which is constrained by the condition $F(G(x, l_y), l_x) \approx x$. To enforce this bidirectional coherence and ensure the structural integrity of the synthesized signals, the cycle-consistency loss is formulated as:

\begin{equation}
\min_{G} L_{cycle} = E_{x \sim P_s} \left[ \left\| F(G(x, l_y), l_x) - x \right\|_1 \right]
\end{equation}

\noindent where $l_y$ and $l_x$ denote the label vectors for the target and source domains, respectively. In the proposed CycleML-AC framework, the cycle-consistent loss serves as a critical structural anchor rather than a mere stability constraint. From a signal-processing perspective, a healthy vibration signal $x$ contains essential "background" information, such as the fundamental rotational frequencies and the unique noise floor of the specific machine state. By enforcing $F(G(x)) \approx x$, the model is compelled to preserve these domain-invariant frequency structures during the translation process.

Specifically, this mechanism ensures that the generator $G$ learns a residual modulation, adding fault-specific impulses and resonance characteristics to the original spectral baseline, rather than discarding the input context to produce a generic fault pattern that is detached from physical meaning. This bijective mapping effectively alleviates the mode collapse issue commonly observed in standard GANs, which often struggle to preserve diversity under limited data conditions. By anchoring the hidden representations in the shared latent space of a single machine's operational cycle, the model mitigates the degeneracy of adversarial learning \cite{li2017alice}. Consequently, the synthesized fault samples not only exhibit high diversity but also preserve the realistic spectral signatures of the specific equipment, thereby significantly improving the reliability of subsequent diagnostic tasks.

\begin{figure}
  \centering
  \includegraphics[width=0.64\linewidth]{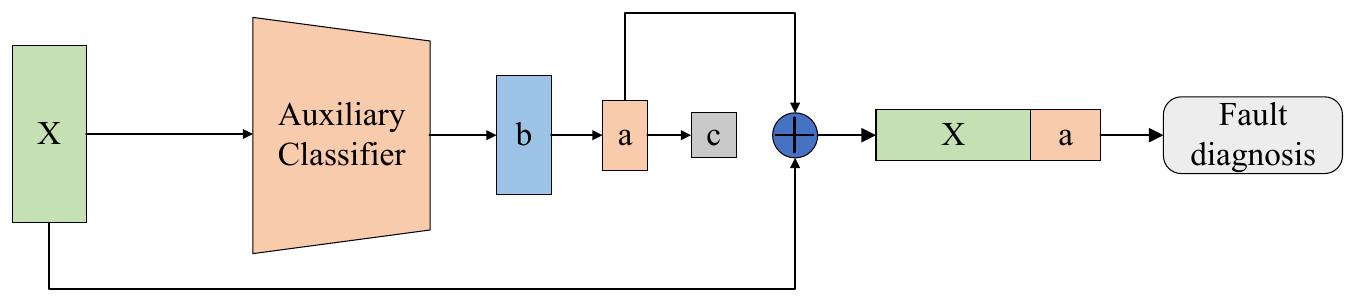}
  \caption{Flowchart of feature transformation}
  \label{fig:feature-transform}
\end{figure}

Combined with the adversarial loss and the loss from auxiliary classifier, the optimization function of generator is formulated as following form:

\begin{equation}
\min_{G} L_{WGAN}^{G} = L_{adv} + \lambda_1 L_{CIB} + \lambda_2 L_{cycle}
\end{equation}

\noindent where $\lambda_1$ and $\lambda_2$ represent the weight factors to regulate the impact of these two losses. Note that the objective function pertains only to half of the entire architecture; the other half is its mirror representation.

By integrating adversarial, domain-consistent, and cycle-consistency constraints, the model learns class-conditioned translations from the shared healthy source domain to the target fault domains represented during meta-training. The generated samples are intended to exhibit the characteristics of these known target classes while retaining information from the source-domain distribution. This strategy expands the limited training data available for the fault classes included in the current study and supports the subsequent diagnostic stage. \textbf{Table~\ref{tab:architecture}} summarizes the network configuration, where Conv denotes a convolutional layer, BN denotes batch normalization, Dropout denotes a dropout layer, Max1D denotes one-dimensional max pooling, and FC denotes a fully connected layer.

\paragraph{Training Strategy:}

As described in \textbf{Algorithm~\ref{alg:training}}, after initializing the networks $G, F, D_x, D_y$ and $C$ with parameters, the algorithm enters the first inner loop, iterating over a batch of tasks from the meta-training set. For each task $T_i$, the algorithm samples $x_s^i, y_s^i$ from source domain training set and $x_i^S, y_i^S$ from support set of target domain set. These samples are utilized for the meta training by inputting into CycleML-AC. Then, the total losses for the discriminators $D_x$, $D_y$ are estimated, and their gradients are computed individually. Based on the gradient ascent step, adapted parameters of the discriminators for each task are calculated, taking into account the learning rate $\alpha$. The updated parameters $\theta'^n_{D_x}, \theta'^n_{D_y}$ are used to calculate the loss on the query set, which guides the meta-learning process.

After the local gradient update for $D_x, D_y$ is done, the outer loop samples new data from query set to estimate the gradient for each task. In this process, the gradients from each task are aggregated after a specified number of epochs, leading to the subsequent update of the final parameter $\theta$. Note that the algorithm uses average value of second-order derivative gradient for each task to update $\theta_{D_x}, \theta_{D_y}$ in outer loop. Therefore, this update is also known as a global gradient update. The primary benefit of this approach is its ability to extract common features across tasks. Moreover, it aids in determining the optimal value of $\theta$, enhances generalization across the set of tasks by minimizing the overall loss. The same process of adaptation and updating is repeated for the generator network $G, F$ and classifier $C$. This iterative process continues until the models have converged.

\subsection{Optimization Strategy and Stability}
\label{subsec:optimization_strategy}

The optimization follows the update order in Algorithm~\ref{alg:training}. One alternating update cycle contains the support-set inner update and query-set outer update for each network block. The discriminator block is optimized for five epochs. It is followed by one generator epoch and one auxiliary-classifier epoch.

The gradient penalty regularizes the discriminator and reduces abrupt changes in its output gradients. It does not provide a convergence guarantee. The coefficients in the generator objective are kept fixed across cycles and runs. During the generator update, the classifier parameters are fixed while the auxiliary class-consistency loss is back-propagated through the classifier to the generator. During the classifier update, only real labeled training samples update the classifier parameters.

The alternating schedule separates discriminator, generator, and classifier updates, but it does not remove interactions among their objectives. The combined GAN and MAML optimization is nonconvex. A general global-convergence guarantee is therefore not available. We evaluate its empirical stability using repeated loss trajectories, generator-gradient norms, and pairwise gradient cosine similarities in the experimental section.

\subsection{Feature Transformation}

To address the domain shift problem \cite{fu2015transductive}, where generated samples in the feature space deviate from actual data distributions, a feature transformation operation is applied to the synthesized samples before fault diagnosis. Unlike previous generative fault diagnosis approaches that incorporate label information only during training and disregard it during classification, often resulting in generated samples that lack strong alignment with their corresponding labels, this study exploits the output $a$ from the last hidden layer of the well-trained auxiliary classifier $C$. This output encapsulates more comprehensive attribute information while minimizing redundant feature data. By concatenating $a$ with the generated fault samples, the proposed method effectively transforms the synthesized data into highly discriminative fault features. This enhancement improves the accuracy and robustness of the classification process, thereby boosting the overall performance of the fault diagnosis framework. The transformation procedure is illustrated in \textbf{Fig.~\ref{fig:feature-transform}}. Initially, the classifier is derived from the unified model, and synthesized samples from the trained generator and raw samples from training set are fed into it. The resulting output from the final hidden layer $a$ is then extracted and concatenated with the fault samples to produce more distinctive fault feature representations. The concatenation process is mathematically formulated as follows:

\begin{equation}
x_t = x \oplus a
\end{equation}

Where $x_t$ is the transformed feature and $\oplus$ represents the concatenation operation along their single dimension as shown in \textbf{Fig.~\ref{fig:feature-transform}}. It is crucial to highlight that concatenation operations occur once the complete model training is finished and prior to the training of the classification model. During the testing phase, test samples are similarly transformed in the same manner before predictions are made.

The ablation settings separate the two roles of the auxiliary classifier. When auxiliary class-consistency is disabled, $L_{ac}$ no longer updates the generator, while the classifier remains trained for feature extraction and FT remains active. When FT is disabled, only the concatenation $x\oplus a$ is removed from the diagnostic input. Auxiliary class-consistency remains active during generator training.

\subsection{Theoretical Rationale for Integration}

The integration of Cycle-GAN, MAML, and information-theoretic constraints in CycleML-AC represents a strategic synergy rather than a simple combination of techniques. This architecture is specifically designed to resolve the inherent conflict between extreme data scarcity and generative fidelity. While standard GANs often succumb to mode collapse under limited samples, the MAML framework provides a robust meta-initialization that facilitates rapid task adaptation across different fault categories. Concurrently, the cycle-consistent mechanism ensures that the generated signals remain grounded in the physical spectral baseline of the healthy state, preventing the generation of physics-detached patterns. Moreover, the auxiliary classifier, regulated by the Information Bottleneck principle, forces the model to extract highly discriminative and non-redundant attributes. This closed-loop optimization ensures that the feedback to the generator is both physically realistic and statistically distinct. By unifying these modules, the model effectively captures the shared manifold of fault characteristics while preserving inherent background features.

\subsection{Sample Evaluation and Fault Diagnosis}

\paragraph{Synthetic Sample Generation and Evaluation:}

After training the generative network, the \(G\) network is utilized while keeping the remaining components fixed. A batch of samples from normal domain are passed to the trained \(G\) network together with the specified class vector to generate fault samples. It can generate synthetic samples for all the necessary classes. Then, the feature transformation is conducted on synthetic data and testing samples to construct new and more discriminative training and testing set. 

Following the generation of samples, the quality assessment is conducted in two ways. First, a quantitative evaluation is performed by calculating the Pearson correlation coefficient (PCC) and cosine similarity (CS) to measure the degree of similarity between the generated samples and their real counterparts.Second, Maximum Mean Discrepancy (MMD) is introduced to measure the distance between the distributions of synthesized and authentic fault samples.Finally, a visualization analysis is conducted through the t-distributed Stochastic Neighbor Embedding (t-SNE) to demonstrate the comparison between generated features and real ones.

\begin{figure}[t]
  \centering
  \includegraphics[width=0.64\linewidth]{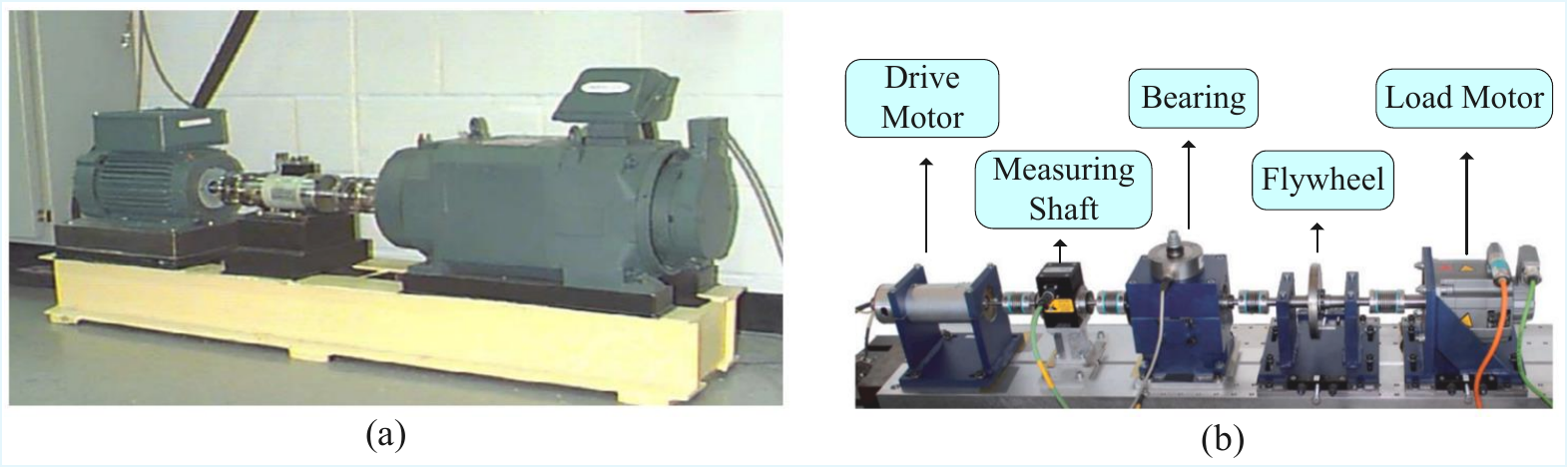}
  \caption{Examination setups for Case I (a) and II (b)}
  \label{fig:bearing-test-setups}
\end{figure}

\paragraph{Fault Diagnosis:}

After constructing the new training and testing sets via feature transformation, the fault diagnosis process is carried out. For label inference, several classification models are employed, including the linear support vector machine (LSVM), nonlinear random forest (NRF), and multi-layer perceptron (MLP). All classifiers are implemented using the scikit-learn framework. More details can be found at https://github.com/jie3040/CycleML-AC.

\section{Experimental Validation}

To confirm the efficacy of the proposed method, this research conducts experimental verification and analysis using three bearing data sets as the research subjects. Subsequently, a comparative analysis will be conducted between the proposed method and other advanced methods, utilizing benchmarks as the basis for evaluation.

\subsection{Experimental Protocol and Statistical Analysis}

Each case uses a fixed class-stratified test set containing 200 samples per class in Cases I and II and 100 samples per class in Case III. Five independent runs use random seeds 0, 1, 2, 3, and 4. In each run, the limited training samples are resampled from non-test data, every model is reinitialized, and all methods use the same data indices.

Cases I and II use 1000 healthy samples and 3, 6, 9, 12, 15, or 18 samples per fault class. Case III uses the same limited sizes for all eight classes. The support-to-query ratio is 2 to 1. Synthetic fault samples are added at ratios of 1, 2, 3, and 4, and a ratio of 4 is used in the main comparisons. Diagnosis is performed with SVM, RF, and MLP. Case I with three samples per fault class is used for mechanism analysis. Performance is evaluated using accuracy, macro-precision, macro-recall, macro-F1, and balanced accuracy. Each metric is reported as the mean, sample standard deviation, and two-sided 95\% confidence interval over the five runs.

\begin{table}[t]
\centering
\caption{DETAILS OF DATASET FOR CASE I}
\label{tab:case-i-data}
\begin{adjustbox}{max width=\linewidth}
\begin{tabular}{lcccccccccc}
\hline
Sample class & Inner1 & Inner2 & Inner3 & Ball1 & Ball2 & Ball3 & Outer1 & Outer2 & Outer3 & Normal \\
\hline
Load(hp) & 2 & 2 & 2 & 2 & 2 & 2 & 2 & 2 & 2 & 2 \\
Damage diameters(inches) & 0.007 & 0.014 & 0.021 & 0.007 & 0.014 & 0.021 & 0.007 & 0.014 & 0.021 & --- \\
Sample length & 1024 & 1024 & 1024 & 1024 & 1024 & 1024 & 1024 & 1024 & 1024 & 1024 \\
Class label & 0 & 1 & 2 & 3 & 4 & 5 & 6 & 7 & 8 & 9 \\
\hline
\end{tabular}
\end{adjustbox}
\end{table}

\subsection{Case I: Case Western Reserve University Bearing Dataset}

\paragraph{Data Description and Preprocessing:}

The dataset employed in this study generated by the Electrical Engineering Laboratory at Case Western Reserve University. This dataset is publicly accessible via the Bearing Data Center Website \cite{CWRU_Bearing_Data}. The experimental setup or test rig is depicted in \textbf{Fig.~\ref{fig:bearing-test-setups} (a)}. The rig encompasses a torque sensor, two motors, a dynamometer, and various control mechanisms. The selected case study utilized data captured while a motor was in operation at a load of 2HP and a speed of 1750 rpm. The sensors that captured this data were strategically placed on the drive end of the bearing. Utilizing electrodischarge machining, single point defects were introduced on the inner race, outer race, and the ball element of the bearings. The vibrational data was recorded in a sampling rate of 12 kHz and the categorized fault types within this data set were normal condition, inner race fault, outer race fault and ball fault. Alongside this categorization, the respective damage diameters were indicated as either 0.007, 0.014, or 0.021 inches. Therefore, the data comprises 10 classes of samples, identified as Normal, Ball1, Ball2, Ball3, Inner1, Inner2, Inner3, Outer1, Outer2, and Outer3, as detailed in \textbf{Table~\ref{tab:case-i-data}}.

For each class, the sample includes 12510 data points approximately, and in this study, it is segmented by the sliding window to form an input matrix of size 2000*1024. Then, FFT is applied, obtaining 2000 frequency domain samples per class. Given the symmetry in the frequency domain signal, only the initial 512 points are considered, making the length of each frequency domain sample 512. Next, 200 samples from each class are selected to form a test set. Finally, samples are randomly chosen from the remaining 1800 samples of each class according to a specific quantity to construct the training subset. For the normal class, a total of 1000 samples were chosen to constitute the training set. In contrast, for the fault class, a significantly smaller and varied number of samples were selected to meet the requirements of limited data availability.

\begin{table}[t]
\centering
\caption{QUANTITATIVE EVALUATION (PCC, CS, AND MMD) OF GENERATED SAMPLES IN CASE I}
\label{tab:case-i-sample-quality}
\begin{adjustbox}{max width=\linewidth}
\begin{tabular}{lccccccccc}
\hline
Fault class & 0 & 1 & 2 & 3 & 4 & 5 & 6 & 7 & 8 \\
\hline
PCC & 0.7506 & 0.7113 & 0.8535 & 0.7205 & 0.7024 & 0.7252 & 0.7611 & 0.8290 & 0.7754 \\
CS & 0.9705 & 0.8917 & 0.8109 & 0.8287 & 0.8980 & 0.8535 & 0.8445 & 0.8707 & 0.8803 \\
 \textbf{MMD} & \textbf{0.0412} & \textbf{0.0527} & \textbf{0.0381} & \textbf{0.0614} & \textbf{0.0559} & \textbf{0.0483} & \textbf{0.0426} & \textbf{0.0397} & \textbf{0.0441} \\
\hline
\end{tabular}
\end{adjustbox}
\end{table}

\begin{table}[t]
\centering
\caption{CLASSIFICATION ACCURACY (IN\%) USING ORIGINAL DATASET VERSUS AUGMENTED DATASET IN CASE I}
\label{tab:case-i-accuracy}
\begin{adjustbox}{max width=\linewidth}
\begin{tabular}{l|ccccccccccccccc}
\hline
Training & \multicolumn{3}{c}{Original} & \multicolumn{3}{c}{2*samples} & \multicolumn{3}{c}{3*samples} & \multicolumn{3}{c}{4*samples} & \multicolumn{3}{c}{5*samples} \\
\cline{2-16}
size & SVM & RF & MLP & SVM & RF & MLP & SVM & RF & MLP & SVM & RF & MLP & SVM & RF & MLP \\
\hline
3*9 & 36.48 & 35.24 & 42.33 & 52.62 & 32.50 & 45.19 & 76.17 & 55.20 & 64.02 & 97.76 & 85.73 & 98.12 & 99.09 & 80.42 & 94.99 \\
6*9 & 42.55 & 37.67 & 43.49 & 80.46 & 74.25 & 80.62 & 86.01 & 80.52 & 88.99 & 98.35 & 94.31 & 99.81 & 98.92 & 95.23 & 97.05 \\
9*9 & 75.14 & 73.96 & 68.40 & 81.69 & 77.31 & 72.46 & 96.68 & 92.57 & 93.81 & 99.71 & 96.05 & 99.58 & 100 & 99.47 & 100 \\
12*9 & 90.78 & 89.85 & 91.02 & 99.23 & 99.11 & 100 & 99.84 & 99.41 & 98.05 & 99.00 & 98.83 & 99.80 & 100 & 98.04 & 99.45 \\
15*9 & 97.23 & 94.24 & 95.78 & 99.90 & 97.62 & 98.55 & 99.57 & 98.65 & 99.16 & 100 & 98.70 & 98.66 & 100 & 98.59 & 100 \\
18*9 & 98.30 & 96.70 & 98.44 & 100 & 100 & 100 & 100 & 99.97 & 99.38 & 100 & 99.93 & 99.91 & 99.94 & 99.64 & 100 \\
\hline
\end{tabular}
\end{adjustbox}
\end{table}

\begin{figure}[t]
\centering
\begin{minipage}{0.32\textwidth}
    \centering
    \includegraphics[width=\linewidth]{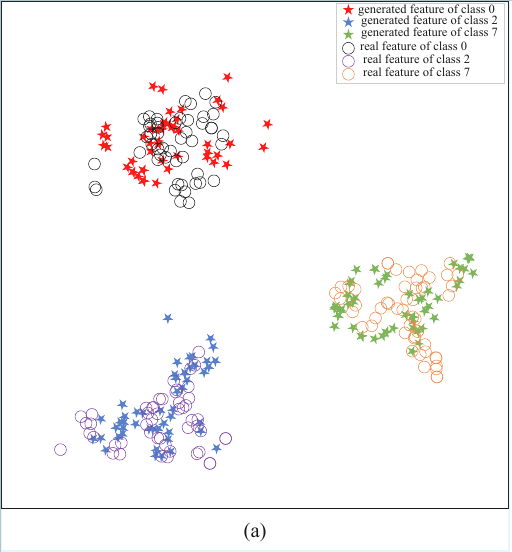}
\end{minipage}
\hfill
\begin{minipage}{0.32\textwidth}
    \centering
    \includegraphics[width=\linewidth]{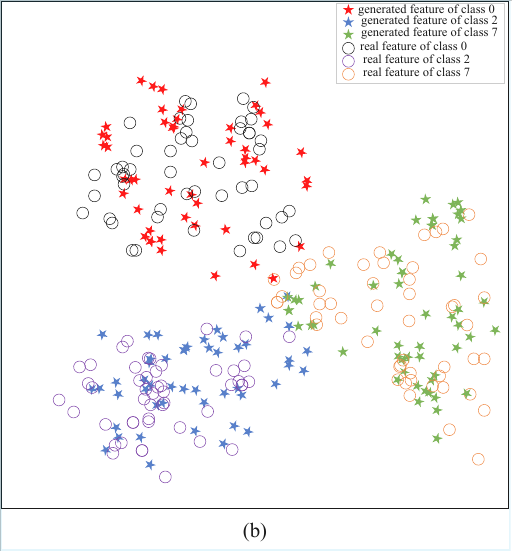}
\end{minipage}
\hfill
\begin{minipage}{0.32\textwidth}
    \centering
    \includegraphics[width=\linewidth]{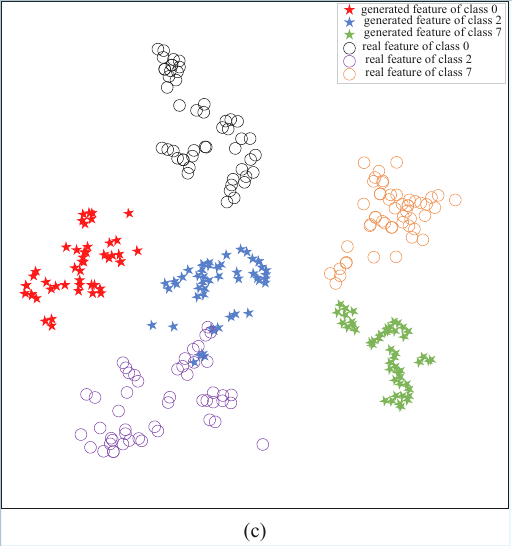}
\end{minipage}
\caption{t-SNE visualization of generated and authentic features in Case I. (a) Full CycleML-AC. (b) Without FT while auxiliary class-consistency remains active during generator training. (c) Without auxiliary class-consistency while FT remains active}
\label{fig:visual_case1}
\end{figure}

\paragraph{Parameters Selection and Training:}

The parameters of the CycleML-AC model were selected through experimentation. The details of network layers have been illustrated in Section III. The learning rate parameters for the discriminators and generators were empirically tuned within the ranges of $0.005 \sim 0.015$ (0.01) and $0.05 \sim 0.15$ (0.1), respectively, for the inner and outer loops, with Adam adopted as the optimizer. For the auxiliary classifier, the learning rates were selected from $0.0005 \sim 0.0015$ (0.001) for the inner loop and $0.005 \sim 0.015$ (0.01) for the outer loop. The default loss weights were set to $\lambda_1=1$ and $\lambda_2=10$. A one-factor-at-a-time analysis was conducted in Case I at the $3\times9$ setting. We varied $\lambda_1$ over $\{0,0.5,1,2\}$ while fixing $\lambda_2=10$. We then varied $\lambda_2$ over $\{0,5,10,20\}$ while fixing $\lambda_1=1$. In Eq.~(13), $\lambda_1$ weights the complete $L_{CIB}$ term. Its sensitivity analysis therefore evaluates that complete term and does not isolate its internal components. In the training process, the generator, discriminator, and classifier were trained alternately. Specifically, after every five epochs of training the discriminator, a single epoch of training was dedicated to the generator and classifier.

In the implementation of the MAML update, the training set is organized into tasks. In the case study, the quantity of tasks corresponded to the quantity of faulty classes. For each class, the ratio of the quantity of samples in the support set to the query set was set at 2:1. For instance, if a task set contains only 3 samples, the size of the support set would be 2, while the query set would also comprise 1 sample.

\begin{figure}[t]
\centering
\begin{minipage}{0.45\textwidth}
    \centering
    \includegraphics[width=\linewidth]{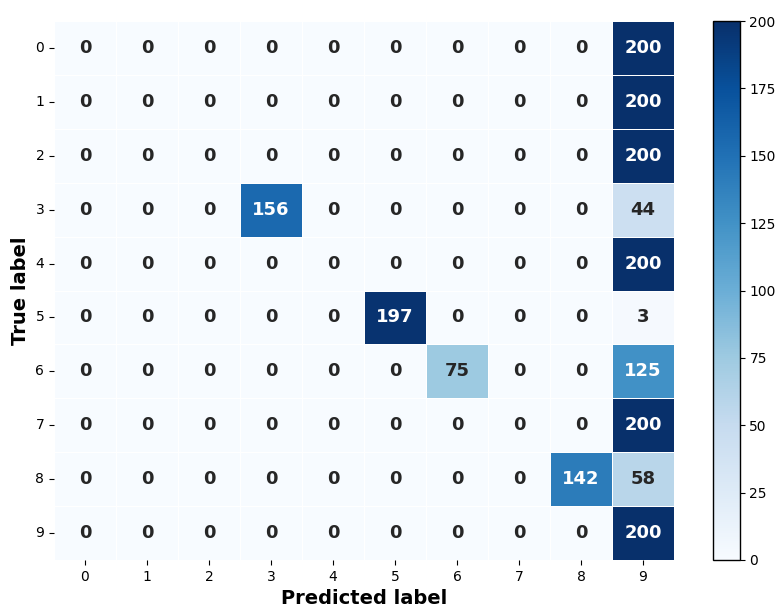}
\end{minipage}
\hfill
\begin{minipage}{0.45\textwidth}
    \centering
    \includegraphics[width=\linewidth]{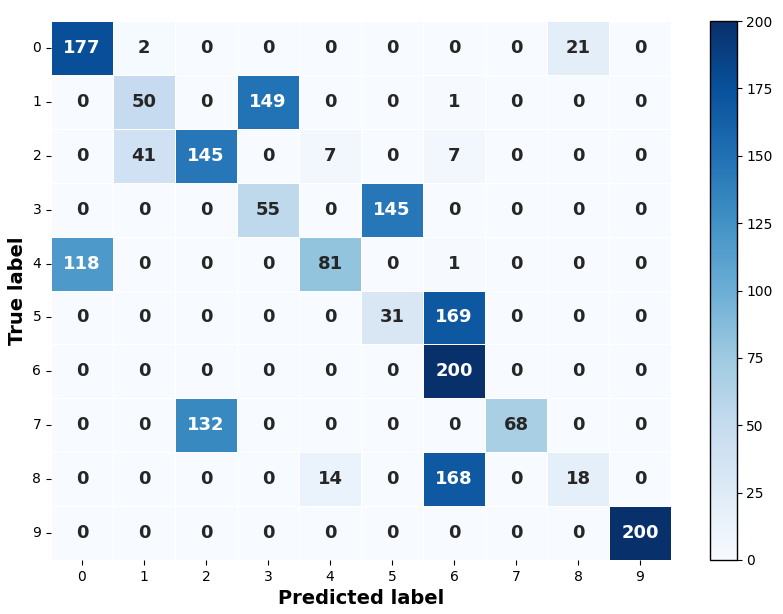}
\end{minipage}

\vspace{0.5cm}

\begin{minipage}{0.45\textwidth}
    \centering
    \includegraphics[width=\linewidth]{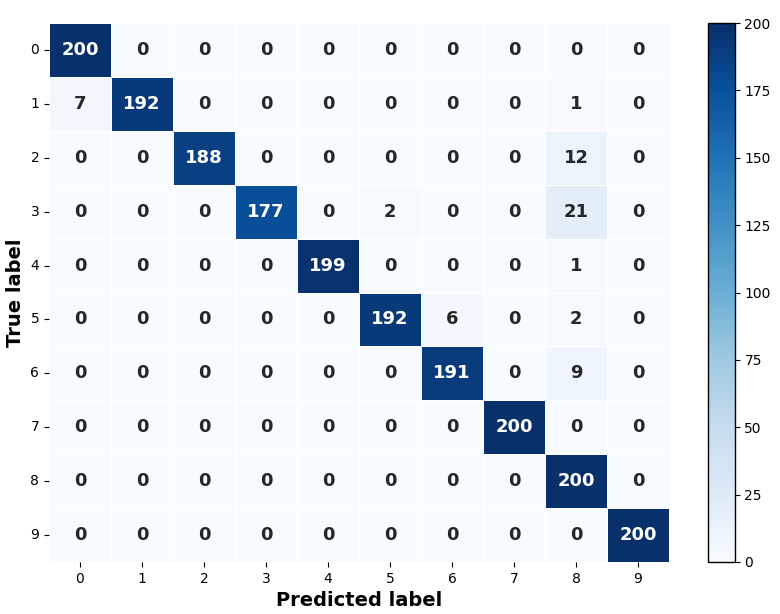}
\end{minipage}
\hfill
\begin{minipage}{0.45\textwidth}
    \centering
    \includegraphics[width=\linewidth]{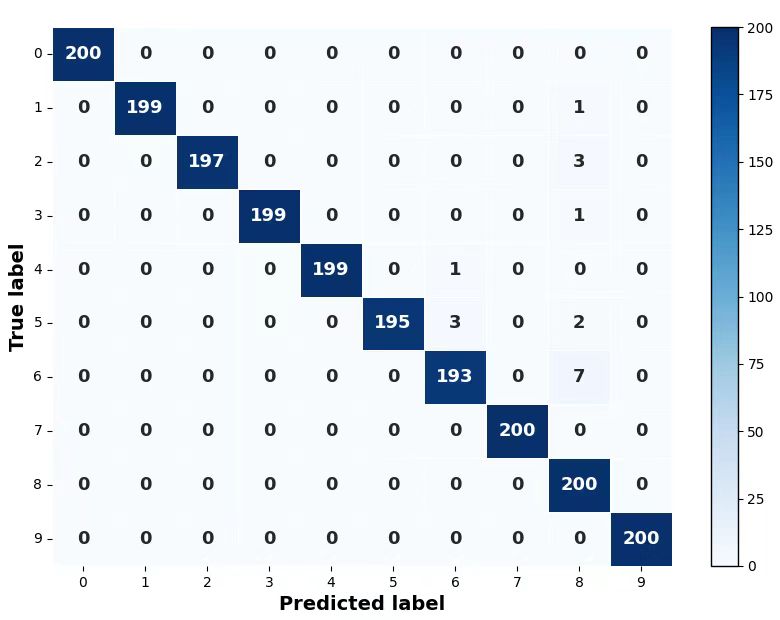}
\end{minipage}

\caption{ Confusion matrices in the scenario of 3*9 by SVM for Case I at various training size: a:(upper left) original. b:(upper right) 2 times. c:(lower left) 4 times. d:(lower right) 5 times.}
\label{fig:confusion_matrices_svm}
\end{figure}

\paragraph{Experimental Results:}

To address the challenge of limited data availability, samples numbering 3, 6, 9, 12, 15, and 18 from each faulty class were introduced into the generative network for training purposes. Upon completion of training, raw samples from the normal class were fed into the trained generator to synthesize new samples of various fault classes and then feature transformation operation is conducted. The quality of these generated fault features was subsequently assessed. Finally, the synthetic features are integrated in to raw training set at 1, 2, 3, and 4 times the original quantity to construct the augmented dataset, which was input into distinct classifiers for the execution of fault diagnosis, as detailed in Section III.

\subparagraph{\textit{(a) Sample Evaluation}}

To evaluate the quality of the synthetic samples, PCC and CS are utilized to quantitatively measure the resemblance between the generated and original samples in the case of 3*9. PCC assesses the correlation, with values above 0.5 indicating a significant correlation. CS, on the other hand, determines the similarity in data distribution by computing the cosine of the angle between two sample vectors. Both metrics scale from 0 to 1, where higher values denote greater similarity. According to \textbf{Table~\ref{tab:case-i-sample-quality}}, the average PCC values exceed 0.7 for all sample classes, and the average CS values are all above 0.8, confirming that the distribution of the generated data closely matches that of the original data.

To provide a more rigorous quantitative evaluation, Maximum Mean Discrepancy (MMD) is introduced alongside PCC and CS to measure the distance between the distributions of synthesized and authentic fault samples. MMD evaluates the similarity of two probability distributions by mapping them into a Reproducing Kernel Hilbert Space (RKHS). A lower MMD value signifies a higher distributional alignment. As summarized in \textbf{Table~\ref{tab:case-i-sample-quality}}, the average MMD values for all fault classes remain at a significantly low level (below 0.07), which, combined with high PCC and CS scores, objectively confirms that the generated samples effectively replicate the statistical characteristics of the original domain.

\begin{table}[t]
\centering
\caption{Comparison (2) results with other methods in Case I}
\label{tab:case-i-comparison}
\small
\setlength{\tabcolsep}{3pt}
\begin{tabular}{lcccccc}
\hline
\multirow{2}{*}{Method} & \multicolumn{6}{c}{Training size} \\
\cline{2-7}
& 3*9 & 6*9 & 9*9 & 12*9 & 15*9 & 18*9\\
\hline
 CycleML-AC & \textbf{97.76} & \textbf{98.35} & \textbf{99.71} & \textbf{99.00} & \textbf{100} & \textbf{100}\\
 SMOTE+FT & 86.43 & 92.15 & 95.42 & 98.11 & 98.76 & 99.40 \\
 Cycle-GAN+FT & 93.17 & 96.52 & 96.81 & 97.03 & 99.32 & 99.18 \\
 ACWGAN-GP+FT & 91.84 & 95.31 & 94.67 & 96.25 & 98.94 & 98.83 \\
 FTGAN+FT & 85.39 & 92.88 & 96.14 & 96.89 & 98.15 & 98.27 \\
\hline
\end{tabular}
\end{table}

\begin{table}[t]
\centering
\caption{Computational Efficiency Comparison in the 3*9 Scenario}
\label{tab:case-i-efficiency}
\small
\setlength{\tabcolsep}{3pt}
\begin{tabular}{lccc}
\hline
\multirow{2}{*}{Method} & Model Size & Training Time & Inference Time \\
                        & (M)        & (min)           & (s)    \\
\hline
 SMOTE & --- & --- & 1.03 \\
 CycleML-AC & 8.92 & 213.61 & 1.46 \\
 Cycle-GAN & 8.45 & 336.82 & 1.14 \\
 ACWGAN-GP & 4.68 & 284.15 & 1.12 \\
 FTGAN & 4.21 & 352.73 & 1.18 \\
 LRSADTLM & 11.37 & 318.46 & 5.71 \\
 MSFormer & 19.54 & 327.09 & 6.48 \\
\hline
\end{tabular}
\end{table}

\begin{table}[htbp]
\centering
\caption{DETAILS OF DATASET FOR CASE II}
\label{tab:case-ii-data}
\begin{adjustbox}{max width=\linewidth}
\begin{tabular}{lccccccc}
\hline
Fault class & Inner1 & Inner2 & Outer1 & Outer2 & IR\&OR1 & IR\&OR2 & Normal \\
\hline
Damage & pitting & pitting & pitting & pitting & pitting & pitting & --- \\
Damage diameters (mm) & 0.25 & 4.5 & 0.25 & 2 & 2 & 4.5 & --- \\
Sample length & 2560 & 2560 & 2560 & 2560 & 2560 & 2560 & 2560 \\
Class label & 0 & 1 & 2 & 3 & 4 & 5 & 6 \\
\hline
\end{tabular}
\end{adjustbox}
\end{table}

\begin{table}[htbp]
\centering
\caption{CLASSIFICATION ACCURACY (IN\%) USING ORIGINAL DATASET VERSUS AUGMENTED DATASET IN CASE II}
\label{tab:case-ii-accuracy}
\begin{adjustbox}{max width=\linewidth}
\begin{tabular}{l|ccccccccccccccc}
\hline
Training & \multicolumn{3}{c}{Original} & \multicolumn{3}{c}{2*samples} & \multicolumn{3}{c}{3*samples} & \multicolumn{3}{c}{4*samples} & \multicolumn{3}{c}{5*samples} \\
\cline{2-16}
size & SVM & RF & MLP & SVM & RF & MLP & SVM & RF & MLP & SVM & RF & MLP & SVM & RF & MLP \\
\hline
3*6 & 52.58 & 44.25 & 69.64 & 74.02 & 55.59 & 81.08 & 95.63 & 84.45 & 92.47 & 96.29 & 92.09 & 95.06 & 95.92 & 91.10 & 97.47 \\
6*6 & 69.21 & 61.90 & 72.70 & 85.79 & 81.14 & 83.26 & 97.31 & 89.87 & 96.33 & 97.07 & 94.93 & 98.79 & 98.84 & 92.89 & 98.39 \\
9*6 & 84.10 & 60.15 & 81.99 & 92.92 & 69.42 & 92.43 & 96.69 & 90.32 & 95.43 & 99.51 & 86.68 & 98.21 & 98.60 & 94.25 & 100 \\
12*6 & 94.91 & 83.59 & 94.53 & 97.42 & 94.37 & 99.06 & 97.95 & 96.17 & 99.93 & 98.71 & 96.31 & 98.69 & 99.44 & 95.79 & 98.68 \\
15*6 & 97.16 & 89.11 & 98.81 & 97.98 & 95.16 & 98.11 & 99.05 & 95.58 & 99.57 & 98.14 & 95.84 & 100 & 99.57 & 97.19 & 99.94 \\
18*6 & 97.28 & 93.37 & 99.65 & 98.71 & 93.87 & 100 & 99.57 & 97.35 & 100 & 100 & 97.77 & 99.84 & 99.91 & 96.15 & 100 \\
\hline
\end{tabular}
\end{adjustbox}
\end{table}

The t-SNE projection in %
\textbf{Fig.~\ref{fig:visual_case1}}%
 provides a qualitative view of generated and authentic features in the %
\ensuremath{\displaystyle 3\times9}%
 setting. The full model shows compact classwise groups with close local overlap between generated and authentic samples. When FT is removed in %
Fig.~\ref{fig:visual_case1}(b)%
, auxiliary class-consistency remains active, but the separation between several classes becomes weaker. When auxiliary class-consistency is removed in %
Fig.~\ref{fig:visual_case1}(c)%
, FT remains active, but larger offsets appear between generated and authentic groups.

These projections are used only for qualitative inspection. They do not establish changes in false-positive rate or sensitivity by themselves. The quantitative component results are reported in \textbf{Table~\ref{tab:e2_ablation}}.

\subparagraph{\textit{(b) Fault Diagnosis:}}

To verify the efficacy of the synthetic samples in fault diagnosis, the study enhanced the quantity of raw samples amounting to 2, 3, 4, and 5 times for the six small cases. Subsequently, the enhanced datasets were input into the trained classifier, and the feature transformation step was applied to construct the new training and testing datasets. Finally, fault diagnosis is conducted through various classifiers, including SVM, RF and MLP. The detailed results are presented in \textbf{Table~\ref{tab:case-i-accuracy}}. From Table~\ref{tab:case-i-accuracy}, it can be observed that with only three initial training samples per class, the average accuracy achieved by SVM was 36.48\%, whereas by adding 3 more samples, classification accuracy increases to 52.62\%. In most cases, accuracy increased proportionally with the size of the augmentation. It is worth noting that with a very small number of samples, this increase is more pronounced. Nevertheless, when the baseline classification accuracy was already over 99\%, further augmentation occasionally resulted in overfitting, as exemplified in the 18×9 scenario. Furthermore, among all tested classifiers, SVM consistently outperformed the others in most cases. In summary, the findings from Table~\ref{tab:case-i-accuracy} suggest that the proposed model substantially enhances the accuracy in most scenarios. Besides, the confusion matrix is utilized to visually represent the diagnosis process of SVM for the 3*9 case, as shown in \textbf{Fig.~\ref{fig:confusion_matrices_svm}}. When original dataset is used, most of the samples are classified incorrectly. As the generated samples adding, the diagnostic accuracy also enhanced gradually. When 5 times data used, only a very small number of samples are misclassified.

\subparagraph{\textit{(c) Comparison with Other Methods:}}

To provide a comprehensive evaluation of the proposed CycleML-AC, this section conducts a two-tiered comparative analysis. First, the model is compared against diverse state-of-the-art diagnostic techniques. Second, a standardized evaluation is performed by integrating the proposed Feature Transformation into baseline methods to isolate the performance gains.

\begin{figure}[t]
  \centering
  \includegraphics[width=\textwidth]{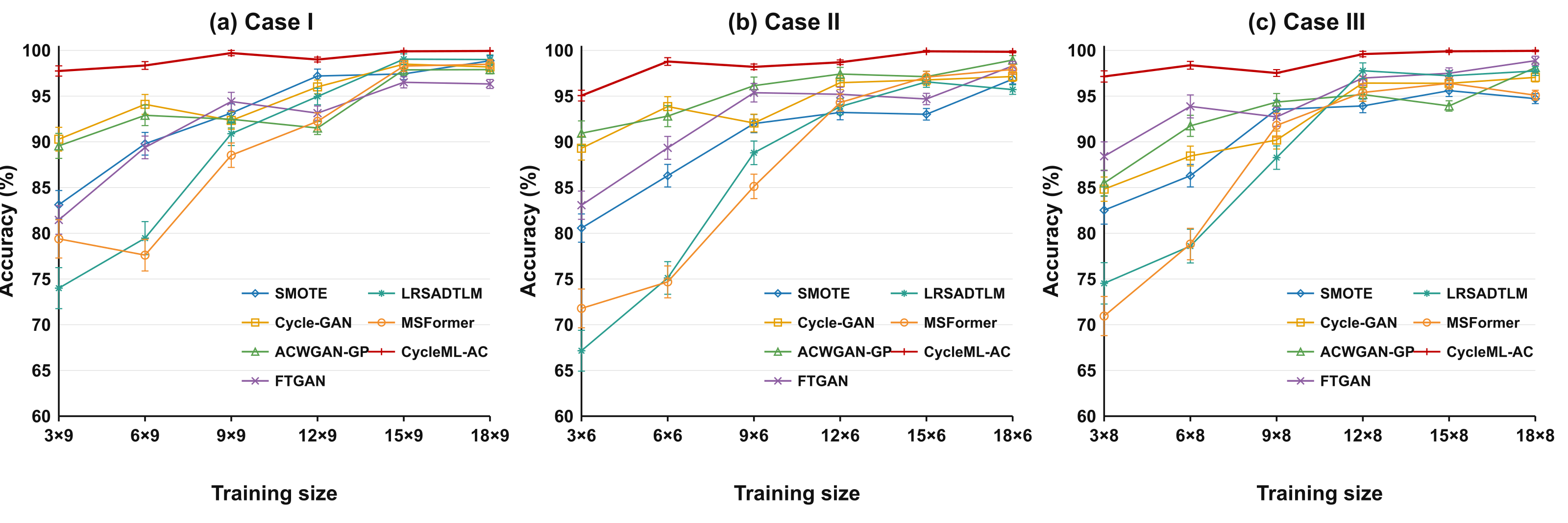}
  \caption{\textbf{Mean diagnostic accuracy across the three case studies. (a) Case I with SVM. (b) Case II with MLP. (c) Case III with MLP. Error bars show the two-sided 95\% confidence interval over five independent runs}}
  \label{fig:e1_combined}
\end{figure}

\hspace{2em}\textit{1) Broad Comparison with Diverse State-of-the-Art Methods:}
In the initial phase, classification accuracy is employed as the primary metric to benchmark the efficacy of the proposed method against several established techniques designed for limited data scenarios. These include SMOTE \cite{chawla2002smote}, Cycle-GAN \cite{zhu2017unpaired}, ACWGAN-GP \cite{li2020novel}, FTGAN \cite{wang2023ftgan}, LRSADTLM \cite{yu2023adaptive}, and MSFormer \cite{cen2023mask}. Among these, SMOTE represents traditional oversampling, while Cycle-GAN, ACWGAN-GP, and FTGAN serve as generative benchmarks. LRSADTLM and MSFormer represent transfer learning and self-supervised transformer architectures, respectively. 

All generative methods add four synthetic samples for each real fault sample, and SVM is used for diagnosis. The results in \textbf{Fig.~\ref{fig:e1_combined}(a)} show the mean accuracy and two-sided 95\% confidence interval from five runs. In the most limited setting of $3\times9$, CycleML-AC reaches 97.75\% accuracy with a sample standard deviation of 0.45 percentage points and a 95\% confidence interval of [97.19\%, 98.31\%]. The strongest baseline is Cycle-GAN with 90.29\% accuracy and a 95\% confidence interval of [88.99\%, 91.59\%]. The macro-precision and macro-F1 of CycleML-AC are 97.59\% and 97.62\%. The complete statistical results are reported in \textbf{Table~\ref{tab:e1_statistics}}.
```

\hspace{2em}\textit{2) Standardized Evaluation under Unified Feature Transformation:} To address potential concerns regarding the fairness of the comparison and to validate whether the performance gains of CycleML-AC stem solely from the Feature Transformation (FT) module or from the intrinsic superiority of its Cycle-GAN + MAML architecture, a secondary set of experiments was conducted. In this phase, the four primary baseline methods (SMOTE, Cycle-GAN, ACWGAN-GP, and FTGAN) were enhanced with the same FT module used in CycleML-AC. The updated comparative results for Case I are summarized in \textbf{Table~\ref{tab:case-i-comparison}}.

As evidenced by the results, the integration of the FT module significantly elevates the performance of all baseline methods compared to their original implementations in Fig.~\ref{fig:e1_combined}. For instance, in the 3$\times$9 scenario, the accuracy of Cycle-GAN increases to 93.17\%, confirming that our proposed feature concatenation strategy is a versatile and potent tool for enhancing feature discriminability. However, despite this "unfair advantage" granted to the baselines, CycleML-AC maintains its leading position across all training sizes, achieving 97.76\% accuracy with only three samples per class. This gap indicates that the synergistic integration of cycle-consistent adversarial training and the meta-learning framework provides a more robust initialization and a more accurate marginal distribution estimation than traditional generative or oversampling models. Consequently, the results reinforce that while Feature Transformation is a critical component, the core architectural innovation of CycleML-AC remains the primary driver of its diagnostic excellence.

\begin{figure}[t]
\centering
\begin{minipage}{0.45\textwidth}
    \centering
    \includegraphics[width=\linewidth]{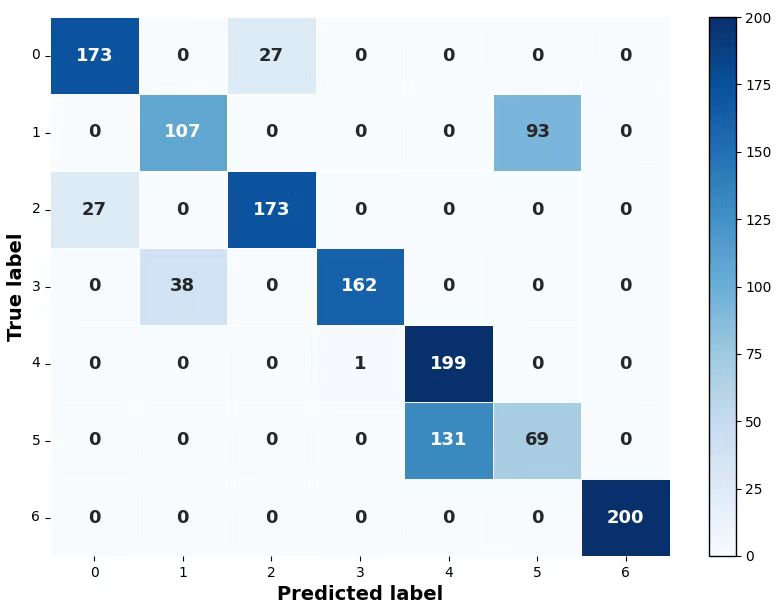}
\end{minipage}
\hfill
\begin{minipage}{0.45\textwidth}
    \centering
    \includegraphics[width=\linewidth]{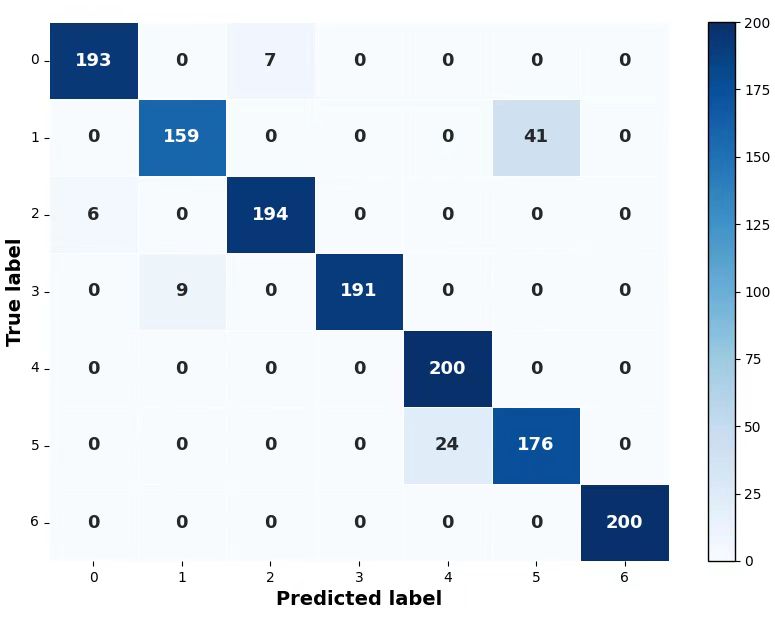}
\end{minipage}

\vspace{0.5cm}

\begin{minipage}{0.45\textwidth}
    \centering
    \includegraphics[width=\linewidth]{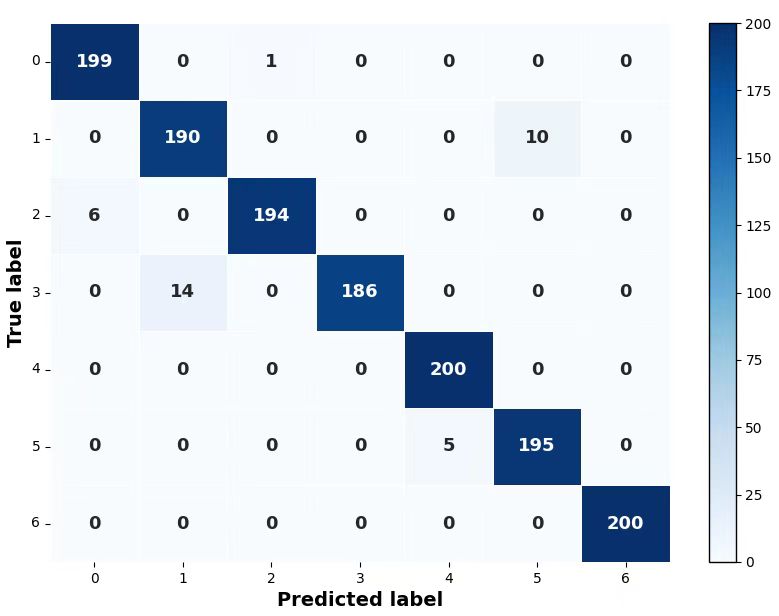}
\end{minipage}
\hfill
\begin{minipage}{0.45\textwidth}
    \centering
    \includegraphics[width=\linewidth]{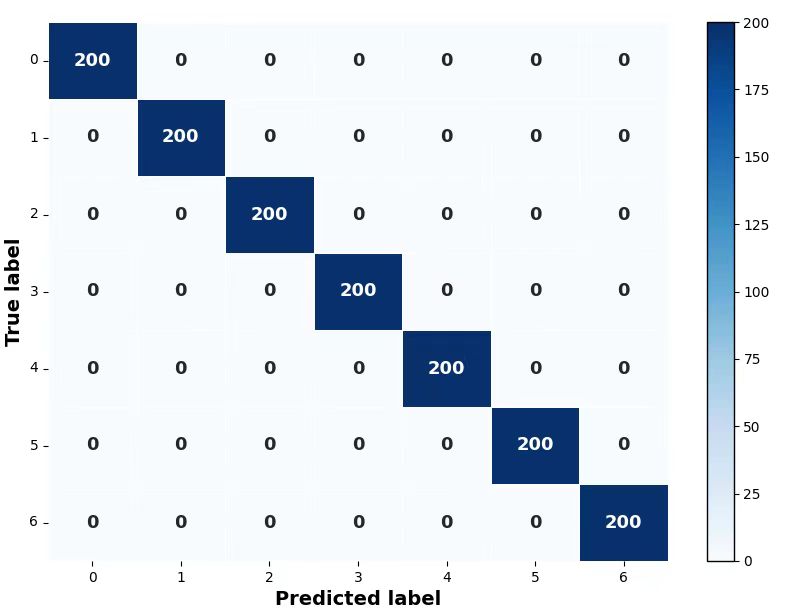}
\end{minipage}

\caption{ Confusion matrices in the scenario of 9*6 by MLP for Case II at various training size: a:(upper left) original. b:(upper right) 2 times. c:(lower left) 4 times. d:(lower right) 5 times.}
\label{fig:confusion_matrices_mlp}
\end{figure}

\subparagraph{\textit{(d) Computational Efficiency Analysis:}}

To evaluate the practical feasibility of the proposed method, a computational efficiency analysis was conducted under the 3$\times$9 scenario. \textbf{Table~\ref{tab:case-i-efficiency}} compares the model size, training time required for loss stabilization, and inference latency across various architectures. As expected, the statistical SMOTE method requires negligible computational overhead. Among the deep learning approaches, CycleML-AC possesses a relatively larger parameter size owing to the dual generator-discriminator pairs and the auxiliary classifier. However, it significantly outpaces other GAN variants in training time. This accelerated convergence stems from the MAML framework and the domain-consistent loss, which provide robust task initialization and stabilize the adversarial training dynamics. During testing, the inference latency of CycleML-AC is marginally higher than single-pair GANs due to the essential feature transformation step. Nonetheless, it remains highly competitive and is substantially faster than attention-based architectures like LRSADTLM and MSFormer, firmly satisfying the latency requirements of real-time industrial diagnostic applications.

\subparagraph{\textit{(e) Component, FT, and Task Analysis}}

The mechanism analysis uses Case I at the $3\times9$ setting with an augmentation ratio of four and SVM diagnosis. Five matched runs use seeds 0 to 4 and the same fixed test set. Each configuration changes only the named factor. The FT analysis compares the raw feature $x$, the classifier feature $a$, the dimension control $x\oplus\mathbf{0}_{d_a}$, and the proposed representation $x\oplus a$. The zero vector has the same dimension as $a$. MMD is calculated between raw generated and authentic fault features before FT. It is not reported for Block D because the four diagnostic representations occupy different feature spaces.

The pooled alternative combines all fault classes into the target domain of one task. The random-pair alternative uses the same number of tasks as the proposed design and assigns an ordered pair of distinct classes to each task. All task-design variants use the same total training data and update budget.Accuracy comparisons use two-sided paired tests across the five matched runs. Holm adjustment is applied to four planned comparisons, and Cohen's $d_z$ is used as the paired effect size.

\begin{table}[t]
\centering
\caption{Component, feature representation, and task-design analysis in Case I at the $3\times9$ setting}
\label{tab:e2_ablation}
\begingroup
\renewcommand{\arraystretch}{1.08}
\setlength{\tabcolsep}{3pt}
\begin{adjustbox}{max width=\linewidth}
\begin{tabular}{lccc}
\hline
Configuration & Accuracy (\%) & Macro-F1 (\%) & MMD \\
\hline
\multicolumn{4}{l}{(A) Staged build-up} \\
Cycle-GAN & 90.29 $\pm$ 1.05 [88.99, 91.59] & 90.01 $\pm$ 1.01 [88.75, 91.26] & 0.0820 $\pm$ 0.0047 [0.0762, 0.0878] \\
Cycle-GAN + MAML & 92.10 $\pm$ 0.87 [91.02, 93.18] & 91.80 $\pm$ 0.82 [90.78, 92.82] & 0.0710 $\pm$ 0.0041 [0.0659, 0.0761] \\
Cycle-GAN + MAML + auxiliary class-consistency & 94.10 $\pm$ 0.67 [93.27, 94.93] & 93.84 $\pm$ 0.64 [93.05, 94.63] & 0.0471 $\pm$ 0.0016 [0.0452, 0.0491] \\
Full CycleML-AC & 97.75 $\pm$ 0.45 [97.19, 98.31] & 97.62 $\pm$ 0.42 [97.10, 98.15] & 0.0471 $\pm$ 0.0016 [0.0452, 0.0491] \\
\hline
\multicolumn{4}{l}{(B) MAML and FT interaction with the other components fixed} \\
Neither MAML nor FT & 90.80 $\pm$ 0.97 [89.60, 92.00] & 90.46 $\pm$ 0.93 [89.31, 91.61] & 0.0595 $\pm$ 0.0037 [0.0549, 0.0641] \\
FT without MAML & 92.60 $\pm$ 0.80 [91.61, 93.59] & 92.28 $\pm$ 0.75 [91.35, 93.21] & 0.0595 $\pm$ 0.0037 [0.0549, 0.0641] \\
MAML without FT & 94.10 $\pm$ 0.67 [93.27, 94.93] & 93.84 $\pm$ 0.64 [93.05, 94.63] & 0.0471 $\pm$ 0.0016 [0.0452, 0.0491] \\
MAML + FT & 97.75 $\pm$ 0.45 [97.19, 98.31] & 97.62 $\pm$ 0.42 [97.10, 98.15] & 0.0471 $\pm$ 0.0016 [0.0452, 0.0491] \\
\hline
\multicolumn{4}{l}{(C) Targeted loss ablation} \\
Full CycleML-AC & 97.75 $\pm$ 0.45 [97.19, 98.31] & 97.62 $\pm$ 0.42 [97.10, 98.15] & 0.0471 $\pm$ 0.0016 [0.0452, 0.0491] \\
Without auxiliary class-consistency & 91.30 $\pm$ 0.95 [90.12, 92.48] & 90.95 $\pm$ 0.90 [89.83, 92.07] & 0.0740 $\pm$ 0.0045 [0.0684, 0.0796] \\
Without cycle-consistency & 89.90 $\pm$ 1.14 [88.49, 91.31] & 89.45 $\pm$ 1.07 [88.12, 90.78] & 0.0830 $\pm$ 0.0051 [0.0767, 0.0893] \\
\hline
\multicolumn{4}{l}{(D) Feature representation} \\
Raw feature $x$ & 94.10 $\pm$ 0.67 [93.27, 94.93] & 93.84 $\pm$ 0.64 [93.05, 94.63] & N/A \\
Classifier feature $a$ & 93.20 $\pm$ 0.71 [92.31, 94.09] & 92.88 $\pm$ 0.69 [92.02, 93.74] & N/A \\
Dimension control $x\oplus\mathbf{0}_{d_a}$ & 94.25 $\pm$ 0.65 [93.44, 95.06] & 93.98 $\pm$ 0.62 [93.21, 94.75] & N/A \\
Proposed representation $x\oplus a$ & 97.75 $\pm$ 0.45 [97.19, 98.31] & 97.62 $\pm$ 0.42 [97.10, 98.15] & N/A \\
\hline
\multicolumn{4}{l}{(E) Meta-learning task design} \\
Proposed classwise healthy-to-fault tasks & 97.75 $\pm$ 0.45 [97.19, 98.31] & 97.62 $\pm$ 0.42 [97.10, 98.15] & 0.0471 $\pm$ 0.0016 [0.0452, 0.0491] \\
Pooled healthy-to-all-fault task & 93.60 $\pm$ 0.75 [92.67, 94.53] & 93.25 $\pm$ 0.70 [92.38, 94.12] & 0.0630 $\pm$ 0.0039 [0.0582, 0.0678] \\
Random class-pair tasks & 91.70 $\pm$ 0.91 [90.57, 92.83] & 91.25 $\pm$ 0.85 [90.19, 92.31] & 0.0730 $\pm$ 0.0044 [0.0675, 0.0785] \\
\hline
\multicolumn{4}{l}{Values are mean $\pm$ sample standard deviation [two-sided 95\% confidence interval] over five runs.} \\
\multicolumn{4}{l}{MMD is calculated on raw generated and authentic fault features before FT.} \\
\multicolumn{4}{l}{Block D omits MMD because its representations occupy different feature spaces.} \\
\hline
\end{tabular}
\end{adjustbox}
\endgroup
\end{table}

The staged build-up in \textbf{Table~\ref{tab:e2_ablation}} shows a consistent change in the three metrics. Cycle-GAN obtains 90.29\% accuracy and an MMD of 0.0820. Adding MAML raises accuracy to 92.10\% and reduces MMD to 0.0710. Adding auxiliary class-consistency further raises accuracy to 94.10\% and reduces MMD to 0.0471. Adding FT produces the full accuracy of 97.75\% and macro-F1 of 97.62\%. Its raw-space MMD remains 0.0471 because FT is applied after generator training.

The interaction block keeps auxiliary class-consistency and cycle-consistency fixed. Accuracy is 90.80\% without MAML and FT, 92.60\% with FT but without MAML, 94.10\% with MAML but without FT, and 97.75\% when both are used. The representation block also separates useful information from added dimension. The zero-vector control reaches 94.25\%, while $x\oplus a$ reaches 97.75\%. The classifier feature $a$ alone reaches 93.20\%. These results show that the gain is not explained by input dimension alone.

The classwise healthy-to-fault tasks reach 97.75\% accuracy. The pooled healthy-to-all-fault task reaches 93.60\%, and random ordered pairs of distinct classes reach 91.70\% under the same task count and support-query budget. The classwise design exceeds the pooled design by 4.15 percentage points. The corresponding Holm-adjusted $p$ value is 0.0013. All four planned comparisons remain significant after Holm adjustment, with adjusted $p$ values below 0.002.

\begin{figure}[t]
  \centering
  \includegraphics[width=\textwidth]{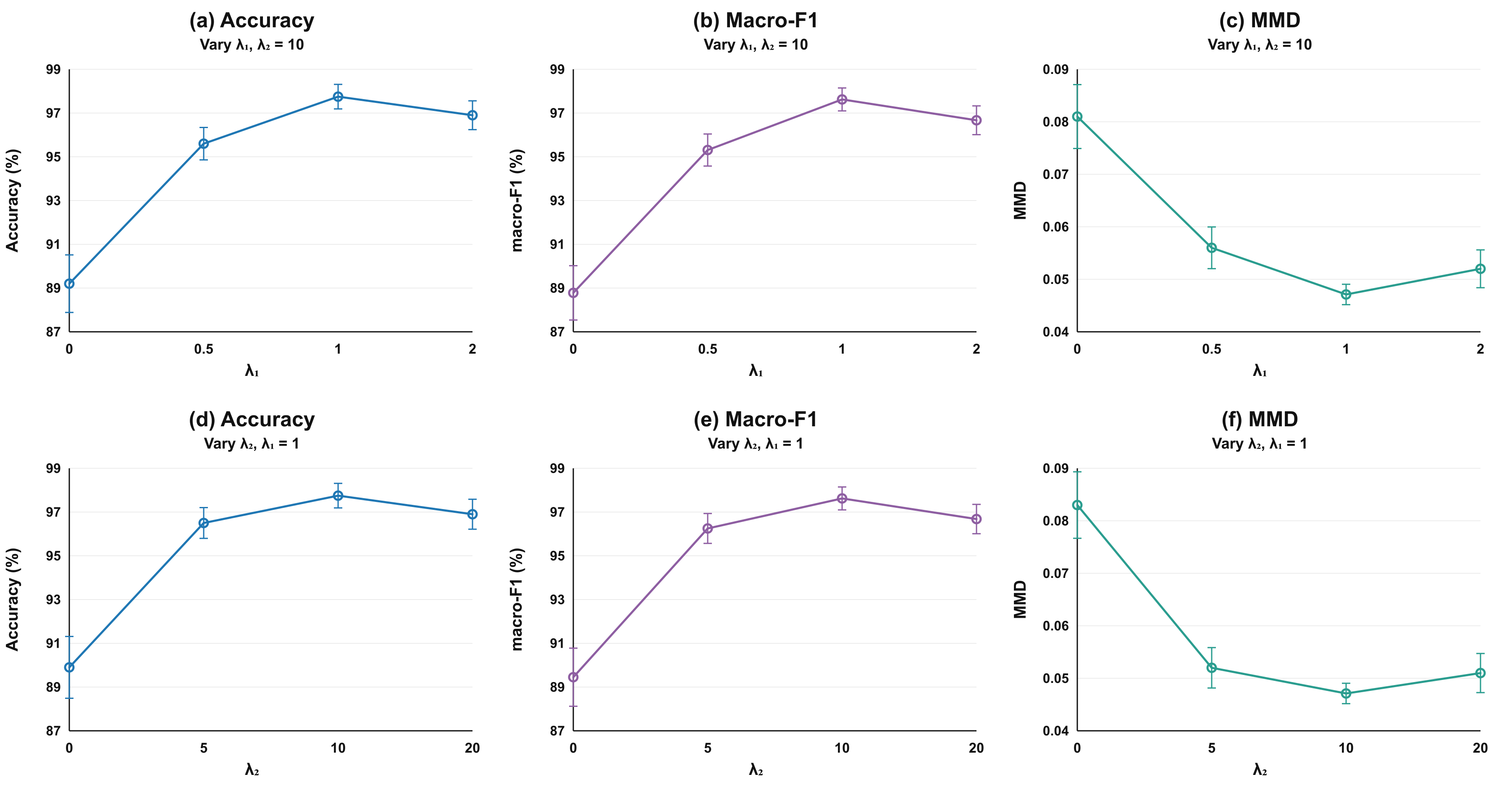}
  \caption{Loss-weight sensitivity in Case I at the $3\times9$ setting. The top row varies $\lambda_1$ while $\lambda_2=10$. The bottom row varies $\lambda_2$ while $\lambda_1=1$. Points show the mean and error bars show the two-sided 95\% confidence interval over five runs}
  \label{fig:e2_sensitivity}
\end{figure}

The tested grid in \textbf{Fig.~\ref{fig:e2_sensitivity}} gives the highest accuracy and macro-F1 and the lowest MMD at $\lambda_1=1$ and $\lambda_2=10$. Setting $\lambda_1=0$ removes the complete $L_{CIB}$ term and reduces accuracy to 89.20\%. This result must not be interpreted as an IB-only or auxiliary-classifier-only ablation. Setting $\lambda_2=0$ removes cycle-consistency and gives 89.90\% accuracy. Values on either side of the default settings produce lower diagnostic scores and higher MMD within the tested grid.

\subsection{Case II: Paderborn University Bearing Dataset}

\paragraph{Data Description and Preprocessing:}

For case II, we utilize the bearing dataset from Paderborn University (PU) \cite{Paderborn_Bearing_Data}. The testing apparatus comprises multiple components: an electric motor, a rolling bearing testing module, a flywheel, a torque-various ball bearings, each exhibiting distinct kinds of damage, which are installed within the bearing testing module to create experimental dataset. In this study, we use the collected data when the test rig runs at n = 1,500 rpm with a radial force on the bearing of F = 1,000 N and a load torque of M = 0.7 Nm. Vibration readings from test bearings, which sustained real damage from accelerated lifetime tests, were captured at 64 kHz frequency. \textbf{Table~\ref{tab:case-ii-data}} provides a detailed breakdown of the samples utilized in this research.

In this case, the raw sample is segmented to form an input matrix of size 2000*2560, which means the sample length is 2560. Similar to Case I, FFT is executed on time-domain signals, resulting in the extraction of 1280 points representing the frequency domain signal. Subsequently, 200 samples from the frequency domain representations of each class are selected to compile a test set. The training subset is then assembled by randomly choosing samples from the remaining pool of 1800 samples in each class, in accordance with a predetermined quantity. Specifically, for the normal class, the training set containing 1000 samples.

\begin{table}[t]
\centering
\caption{CLASSIFICATION ACCURACY (IN\%) USING ORIGINAL DATASET VERSUS AUGMENTED DATASET IN CASE III}
\label{tab:case-iii-accuracy}
\begin{adjustbox}{max width=\linewidth}
\begin{tabular}{l|ccccccccccccccc}
\hline
Training & \multicolumn{3}{c}{Original} & \multicolumn{3}{c}{2*samples} & \multicolumn{3}{c}{3*samples} & \multicolumn{3}{c}{4*samples} & \multicolumn{3}{c}{5*samples} \\
\cline{2-16}
size & SVM & RF & MLP & SVM & RF & MLP & SVM & RF & MLP & SVM & RF & MLP & SVM & RF & MLP \\
\hline
3*8 & 71.73 & 70.00 & 77.76 & 78.52 & 65.53 & 76.55 & 91.14 & 74.91 & 89.50 & 95.34 & 79.89 & 97.16 & 95.11 & 83.45 & 95.05 \\
6*8 & 82.67 & 76.17 & 84.83 & 84.66 & 79.15 & 88.71 & 85.09 & 81.60 & 94.11 & 97.09 & 89.80 & 98.38 & 98.23 & 93.73 & 98.99 \\
9*8 & 89.60 & 81.89 & 90.02 & 88.71 & 83.31 & 90.76 & 90.57 & 82.49 & 99.57 & 95.77 & 91.67 & 97.52 & 96.43 & 91.07 & 98.04 \\
12*8 & 90.21 & 81.93 & 94.25 & 88.44 & 90.89 & 96.06 & 92.53 & 89.74 & 96.98 & 98.28 & 94.56 & 99.60 & 98.93 & 94.97 & 99.81 \\
15*8 & 94.08 & 90.67 & 93.90 & 93.93 & 88.44 & 94.28 & 97.21 & 92.05 & 98.25 & 96.27 & 93.41 & 100 & 98.86 & 96.90 & 98.75 \\
18*8 & 99.46 & 97.14 & 100 & 99.12 & 98.29 & 99.49 & 100 & 99.77 & 100 & 99.95 & 99.03 & 100 & 99.90 & 98.30 & 99.22 \\
\hline
\end{tabular}
\end{adjustbox}
\end{table}

\paragraph{Parameters Selection and Training:}

Like Case I, the learning rate parameters for the discriminators and generators in the inner and outer loops have been established at 0.01 and 0.1, respectively. For the conditional classifier, learning rates are 0.001 and 0.01 for the inner and outer loops respectively. Adam is utilized as the optimization technique. During training, a distinct training pattern was followed: after every five epochs dedicated to training the discriminator, a single epoch was allocated for training the generator and classifier.

\paragraph{Experimental Results:}

\subparagraph{\textit{(a) Fault Diagnosis:}}

Like Case I, generated samples were augmented by factors of 1, 2, 3, and 4 times and subsequently 
incorporated into the raw training set for each of the smaller cases. Following this augmentation, the expanded dataset was utilized to perform fault diagnosis through various classifiers. The average outcomes are presented in \textbf{Table~\ref{tab:case-ii-accuracy}}. As demonstrated in \textbf{Table~\ref{tab:case-ii-accuracy}}, the classification with training set of four raw training samples per class results in an accuracy of 52.58\% in the scenario of 3*6 by SVM. After adding 3 more generated samples into training set, the accuracy rises to 74.02\%. Further, employing five times the number of raw samples for classification yields an accuracy of 95.92\% by SVM. In most of cases, the results indicate a direct correlation between accuracy and the size of the augmented dataset. Furthermore, among all tested classifiers, MLP outperformed the others in most scenarios. In summary, the proposed method are effective in resolving the challenge of fault diagnosis in bearings with limited data availability.

Additionally, a confusion matrix is provided to visually represent the diagnostic process of MLP for case of 9*6, as shown in \textbf{Fig.~\ref{fig:confusion_matrices_mlp}}. From the figure, 131 samples of Class 5 and 93 samples of Class 1 are misclassified using the original dataset. As the generated samples adding, the number of misclassified samples declines gradually. Notably, when the dataset is expanded to five times its original size, the number of samples misclassified is reduced to zero.

\subparagraph{\textit{(b) Comparison with Other Methods:}}

All generative methods add four synthetic samples for each real fault sample, and MLP is used for diagnosis. The results in \textbf{Fig.~\ref{fig:e1_combined}(b)} show the mean accuracy and two-sided 95\% confidence interval from five runs. In the $3\times6$ setting, CycleML-AC reaches 95.06\% accuracy with a sample standard deviation of 0.47 percentage points and a 95\% confidence interval of [94.47\%, 95.65\%]. The strongest baseline is ACWGAN-GP with 90.94\% accuracy and a 95\% confidence interval of [89.59\%, 92.29\%]. The macro-precision and macro-F1 of CycleML-AC are 94.85\% and 94.87\%. The complete statistical results are reported in \textbf{Table~\ref{tab:e1_statistics}}.

\begin{table}[t]
\centering
\caption{\textbf{Multi-metric statistical results in the most data-limited setting of each case}}
\label{tab:e1_statistics}
\begingroup
\renewcommand{\arraystretch}{1.16}
\setlength{\tabcolsep}{4pt}
\begin{adjustbox}{max width=\linewidth}
\begin{tabular}{lccc}
\hline
Method & Accuracy (\%) & Macro-precision (\%) & Macro-F1 (\%) \\
\hline
\multicolumn{4}{l}{Case I, $3\times 9$, SVM} \\
SMOTE & 83.12 $\pm$ 1.25 [81.57, 84.67] & 82.70 $\pm$ 1.21 [81.20, 84.20] & 82.69 $\pm$ 1.22 [81.17, 84.20] \\
Cycle-GAN & 90.29 $\pm$ 1.05 [88.99, 91.59] & 90.00 $\pm$ 1.00 [88.75, 91.24] & 90.01 $\pm$ 1.01 [88.75, 91.26] \\
ACWGAN-GP & 89.56 $\pm$ 1.10 [88.19, 90.93] & 89.25 $\pm$ 1.06 [87.94, 90.56] & 89.26 $\pm$ 1.07 [87.93, 90.59] \\
FTGAN & 81.46 $\pm$ 1.26 [79.90, 83.02] & 81.01 $\pm$ 1.21 [79.50, 82.51] & 80.99 $\pm$ 1.23 [79.47, 82.51] \\
LRSADTLM & 74.00 $\pm$ 1.81 [71.76, 76.24] & 73.41 $\pm$ 1.76 [71.23, 75.60] & 73.37 $\pm$ 1.77 [71.17, 75.58] \\
MSFormer & 79.39 $\pm$ 1.69 [77.30, 81.48] & 78.90 $\pm$ 1.64 [76.86, 80.94] & 78.88 $\pm$ 1.65 [76.82, 80.93] \\
CycleML-AC & 97.75 $\pm$ 0.45 [97.19, 98.31] & 97.59 $\pm$ 0.41 [97.08, 98.10] & 97.62 $\pm$ 0.42 [97.10, 98.15] \\
\hline
\multicolumn{4}{l}{Case II, $3\times 6$, MLP} \\
SMOTE & 80.57 $\pm$ 1.24 [79.03, 82.12] & 80.10 $\pm$ 1.20 [78.61, 81.59] & 80.08 $\pm$ 1.21 [78.58, 81.59] \\
Cycle-GAN & 89.30 $\pm$ 1.04 [88.01, 90.59] & 88.99 $\pm$ 1.00 [87.75, 90.22] & 89.00 $\pm$ 1.01 [87.74, 90.25] \\
ACWGAN-GP & 90.94 $\pm$ 1.09 [89.59, 92.29] & 90.66 $\pm$ 1.04 [89.36, 91.95] & 90.67 $\pm$ 1.05 [89.36, 91.98] \\
FTGAN & 83.07 $\pm$ 1.24 [81.53, 84.62] & 82.65 $\pm$ 1.20 [81.16, 84.13] & 82.64 $\pm$ 1.21 [81.13, 84.14] \\
LRSADTLM & 67.16 $\pm$ 1.80 [64.92, 69.39] & 66.45 $\pm$ 1.75 [64.27, 68.62] & 66.39 $\pm$ 1.77 [64.20, 68.58] \\
MSFormer & 71.79 $\pm$ 1.71 [69.66, 73.91] & 71.16 $\pm$ 1.66 [69.09, 73.22] & 71.11 $\pm$ 1.68 [69.03, 73.19] \\
CycleML-AC & 95.06 $\pm$ 0.47 [94.47, 95.65] & 94.85 $\pm$ 0.43 [94.31, 95.39] & 94.87 $\pm$ 0.45 [94.32, 95.43] \\
\hline
\multicolumn{4}{l}{Case III, $3\times 8$, MLP} \\
SMOTE & 82.53 $\pm$ 1.23 [81.00, 84.05] & 82.09 $\pm$ 1.19 [80.62, 83.56] & 82.08 $\pm$ 1.20 [80.59, 83.56] \\
Cycle-GAN & 84.83 $\pm$ 1.07 [83.50, 86.15] & 84.43 $\pm$ 1.02 [83.16, 85.70] & 84.43 $\pm$ 1.04 [83.13, 85.72] \\
ACWGAN-GP & 85.50 $\pm$ 1.13 [84.10, 86.90] & 85.12 $\pm$ 1.08 [83.77, 86.46] & 85.12 $\pm$ 1.10 [83.75, 86.48] \\
FTGAN & 88.42 $\pm$ 1.27 [86.85, 90.00] & 88.10 $\pm$ 1.22 [86.58, 89.62] & 88.10 $\pm$ 1.23 [86.57, 89.63] \\
LRSADTLM & 74.53 $\pm$ 1.82 [72.26, 76.79] & 73.95 $\pm$ 1.78 [71.74, 76.15] & 73.91 $\pm$ 1.79 [71.69, 76.13] \\
MSFormer & 70.95 $\pm$ 1.72 [68.81, 73.09] & 70.31 $\pm$ 1.68 [68.22, 72.39] & 70.26 $\pm$ 1.69 [68.16, 72.36] \\
CycleML-AC & 97.15 $\pm$ 0.50 [96.54, 97.76] & 96.98 $\pm$ 0.46 [96.41, 97.55] & 97.01 $\pm$ 0.46 [96.43, 97.59] \\
\hline
\multicolumn{4}{l}{Values are mean $\pm$ sample standard deviation [two-sided 95\% confidence interval].} \\
\multicolumn{4}{l}{Macro-recall and balanced accuracy equal accuracy because every test class has the same number of samples.} \\
\hline
\end{tabular}
\end{adjustbox}
\endgroup
\end{table}

\subsection{Case III: Real-Time Air Compressor Dataset}

\paragraph{Data Description and Preprocessing:}

This case employs a real-time dataset previously collected by the Intelligent Informatics Laboratory \cite{AIDAR_Air_Compressor_2014} from a single-stage reciprocating air compressor installed in the Department of Electrical Engineering Workshop. The dataset comprises acoustic recordings acquired under eight distinct operating conditions—one representing the healthy state and the remaining seven corresponding to different fault types. The data were recorded using UTP-30 unidirectional microphones.

To simulate faults, defective components were deliberately introduced into the system. For instance, a healthy inlet valve was replaced with a leaky counterpart to induce a leakage fault. Similar procedures were followed to create other fault scenarios. For each condition, 225 samples were recorded at a sampling frequency of 50 kHz over a 5-second duration. In total, the dataset contains 1800 samples, with each sample consisting of approximately 2500 K data points. To prepare the data for further processing, an average windowing method was employed for segmentation \cite{dixit2021intelligent}, followed by a Fourier transform applied to each segment. This process yielded a feature matrix of dimensions 1800 × 128. For experimental evaluation, the training and testing sets were constructed by randomly selecting 20 and 100 samples per class, respectively.

\begin{table}[t]
\centering
\caption{Multi-metric results under the most challenging noise and cross-condition settings in Case I}
\label{tab:e3_robustness}
\begingroup
\renewcommand{\arraystretch}{1.08}
\setlength{\tabcolsep}{3pt}
\begin{adjustbox}{max width=\linewidth}
\begin{tabular}{lccc}
\hline
Method & Accuracy (\%) & Macro-precision (\%) & Macro-F1 (\%) \\
\hline
\multicolumn{4}{l}{Gaussian noise at 0 dB} \\
Cycle-GAN & 70.25 $\pm$ 1.17 [68.80, 71.70] & 69.35 $\pm$ 1.17 [67.89, 70.81] & 69.47 $\pm$ 1.19 [67.99, 70.94] \\
ACWGAN-GP & 68.85 $\pm$ 1.23 [67.32, 70.38] & 67.95 $\pm$ 1.21 [66.45, 69.45] & 68.06 $\pm$ 1.23 [66.53, 69.58] \\
FTGAN & 60.95 $\pm$ 1.44 [59.16, 62.74] & 59.93 $\pm$ 1.45 [58.13, 61.72] & 60.06 $\pm$ 1.44 [58.27, 61.85] \\
MSFormer & 58.70 $\pm$ 1.54 [56.79, 60.61] & 57.65 $\pm$ 1.54 [55.74, 59.56] & 57.78 $\pm$ 1.51 [55.90, 59.66] \\
CycleML-AC & 84.70 $\pm$ 0.64 [83.91, 85.49] & 84.28 $\pm$ 0.67 [83.45, 85.11] & 84.32 $\pm$ 0.66 [83.50, 85.15] \\
\hline
\multicolumn{4}{l}{Train at 2 HP and test at 0 HP} \\
Cycle-GAN & 77.20 $\pm$ 1.19 [75.72, 78.68] & 76.33 $\pm$ 1.16 [74.89, 77.77] & 76.44 $\pm$ 1.16 [75.01, 77.88] \\
ACWGAN-GP & 76.60 $\pm$ 1.23 [75.07, 78.13] & 75.72 $\pm$ 1.27 [74.15, 77.30] & 75.83 $\pm$ 1.28 [74.24, 77.42] \\
FTGAN & 67.40 $\pm$ 1.43 [65.63, 69.17] & 66.38 $\pm$ 1.45 [64.58, 68.18] & 66.49 $\pm$ 1.47 [64.67, 68.32] \\
MSFormer & 64.30 $\pm$ 1.53 [62.40, 66.20] & 63.22 $\pm$ 1.50 [61.36, 65.08] & 63.33 $\pm$ 1.49 [61.48, 65.18] \\
CycleML-AC & 89.40 $\pm$ 0.61 [88.64, 90.16] & 88.95 $\pm$ 0.63 [88.16, 89.74] & 89.00 $\pm$ 0.64 [88.20, 89.80] \\
\hline
\multicolumn{4}{l}{Values are mean $\pm$ sample standard deviation [two-sided 95\% confidence interval] over five runs.} \\
\multicolumn{4}{l}{Macro-recall and balanced accuracy equal accuracy because every test class contains the same number of samples.} \\
\hline
\end{tabular}
\end{adjustbox}
\endgroup
\end{table}

\paragraph{Experimental Results:}

\subparagraph{\textit{(a) Fault Diagnosis:}}

Also, the generated fault samples were augmented at ratios of 1×, 2×, 3×, and 4× and subsequently integrated into the raw training set for each of the small-sample scenarios. The expanded datasets were then used to conduct fault diagnosis using various classifiers. The average diagnostic results are summarized in \textbf{Table~\ref{tab:case-iii-accuracy}}. As shown in \textbf{Table~\ref{tab:case-iii-accuracy}}, when only three real samples per class are available, the diagnostic accuracy achieved by the SVM is 71.73\%. With the addition of six generated samples, the accuracy improves significantly to 91.14\%. Furthermore, when the training set is augmented by a factor of 4, the classification accuracy reaches 97.16\% when using MLP. Among all the evaluated classifiers, MLP always delivers the best performance, while RF exhibits the poorest results under these conditions.

\subparagraph{\textit{(b) Comparison with Other Methods:}}

All generative methods add four synthetic samples for each real fault sample, and MLP is used for diagnosis. The results in \textbf{Fig.~\ref{fig:e1_combined}(c)} show the mean accuracy and two-sided 95\% confidence interval from five runs. In the $3\times8$ setting, CycleML-AC reaches 97.15\% accuracy with a sample standard deviation of 0.50 percentage points and a 95\% confidence interval of [96.54\%, 97.76\%]. The strongest baseline is FTGAN with 88.42\% accuracy and a 95\% confidence interval of [86.85\%, 90.00\%]. The macro-precision and macro-F1 of CycleML-AC are 96.98\% and 97.01\%. The complete statistical results are reported in \textbf{Table~\ref{tab:e1_statistics}}.

\subparagraph{\textit{(c) Multi-Metric Statistical Results}}

The most data-limited setting of each case is summarized in \textbf{Table~\ref{tab:e1_statistics}}. Each test class contains the same number of samples. Accuracy, macro-recall, and balanced accuracy are therefore identical in every run. To avoid repeating the same values, the table presents accuracy, macro-precision, and macro-F1. The accuracy statistics also apply to macro-recall and balanced accuracy.

Across the three most data-limited settings, CycleML-AC obtains the highest mean accuracy and macro-F1 among the compared methods. Its smaller confidence intervals also indicate lower variation across the five runs in these settings.

\subsection{Noise Robustness and Cross-Condition Generalization}

The robustness analysis uses Case I at the $3\times9$ setting with an augmentation ratio of four and SVM diagnosis. CycleML-AC is compared with Cycle-GAN, ACWGAN-GP, FTGAN, and MSFormer. Five matched runs use seeds 0 to 4. The limited training subset is resampled in each run, while every method uses the same data indices.

All models in the noise experiment are trained on clean data. Additive Gaussian noise is applied only to the fixed time-domain test segments at 10 dB, 5 dB, and 0 dB before FFT and normalization. The clean test set is retained as the reference condition. Each SNR uses the same noisy test version for all methods.

For the cross-condition experiment, all training, sample generation, classifier fitting, and model selection use only the 2 HP condition. The fixed test sets are drawn from the 0 HP, 1 HP, 2 HP, and 3 HP conditions with the same ten known classes. The 2 HP result is the source-condition reference. No samples or labels from the other loads are used during training or model selection. This setting evaluates cross-condition domain generalization rather than recognition of previously unseen fault types.

\begin{figure}[t]
  \centering
  \includegraphics[width=\textwidth]{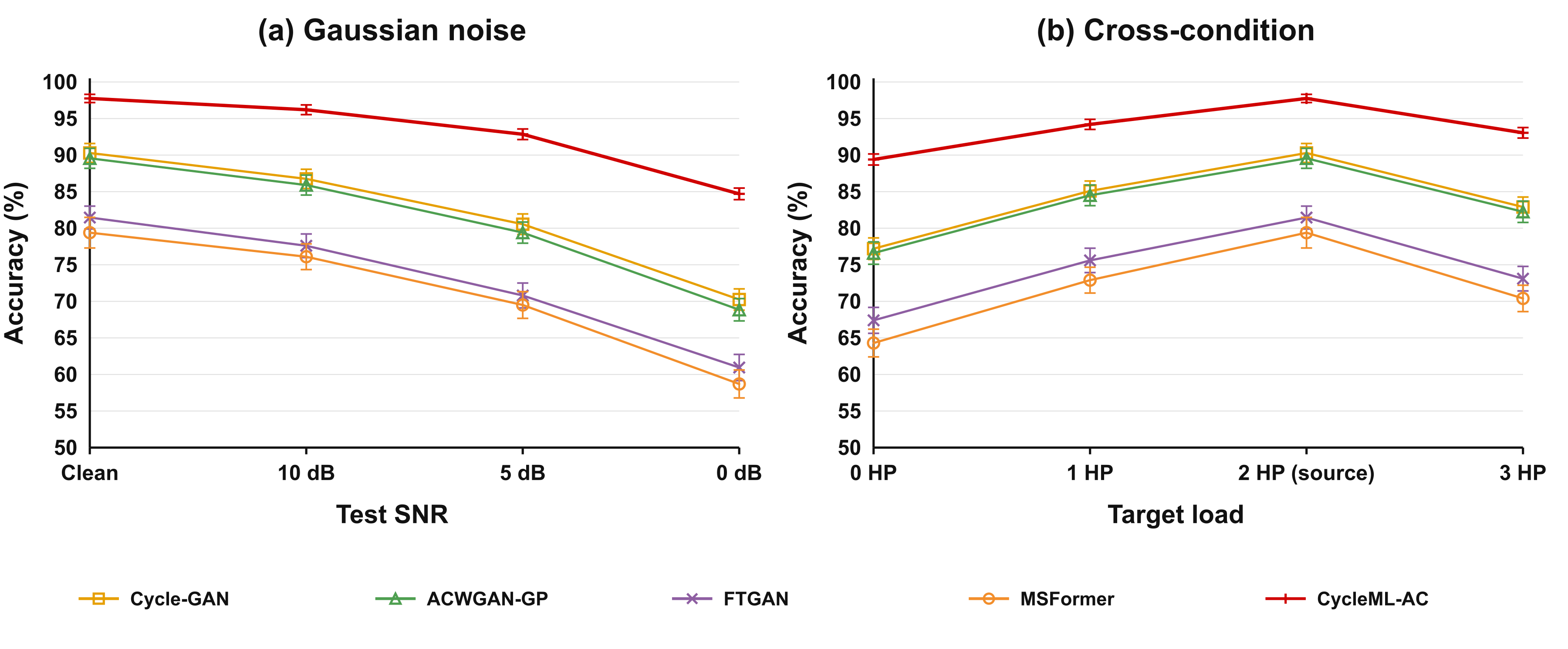}
  \caption{Noise robustness and cross-condition generalization in Case I at the $3\times9$ setting. (a) Clean-trained models evaluated on clean, 10 dB, 5 dB, and 0 dB test signals. (b) Models trained at 2 HP and evaluated at four load conditions. Points show the mean and error bars show the two-sided 95\% confidence interval over five runs}
  \label{fig:e3_robustness}
\end{figure}

The results in \textbf{Fig.~\ref{fig:e3_robustness}(a)} show a gradual decrease in accuracy as the test SNR is reduced. CycleML-AC obtains 97.75\% on clean signals, 96.20\% at 10 dB, 92.85\% at 5 dB, and 84.70\% at 0 dB. Its decrease from clean signals to 0 dB is 13.05 percentage points. At 0 dB, Cycle-GAN is the strongest baseline with 70.25\% accuracy and a 95\% confidence interval of [68.80\%, 71.70\%]. The macro-F1 of CycleML-AC is 84.32\% in this setting, as reported in \textbf{Table~\ref{tab:e3_robustness}}.

The cross-condition results in \textbf{Fig.~\ref{fig:e3_robustness}(b)} use 2 HP as the only training condition. CycleML-AC obtains 94.20\% accuracy at 1 HP, 93.05\% at 3 HP, and 89.40\% at 0 HP. Its decrease from the 2 HP reference to 0 HP is 8.35 percentage points. Cycle-GAN reaches 77.20\% at 0 HP, which is a decrease of 13.09 percentage points from its source-condition reference. At 0 HP, CycleML-AC obtains a macro-F1 of 89.00\%.

These experiments evaluate controlled Gaussian noise and load changes among the fault classes represented during training. They do not evaluate previously unseen fault types, sensor drift, or adaptation using target-condition data. The results therefore support only the tested noise-robustness and cross-condition domain-generalization settings.

\section{Conclusion}

In condition-based maintenance of rotary machine, intelligent fault diagnosis encounters challenges due to the limited availability of fault data, which significantly impacts the accuracy and stability of the diagnostic process. Addressing this challenge, a novel fault diagnosis method CycleML-AC is proposed based on Cycle-GAN within MAML training framework in this study. This approach effectively generates high-quality fault samples, augmenting the training dataset utilized in fault diagnosis. Furthermore, this research introduced an auxiliary classifier in the model to impose a domain-consistent constraint on the generator and feature transformation is applied to build new training and testing set before final diagnosis. The efficacy of this proposed method has been validated through three distinct case studies. Additionally, in comparison with other state-of-art methods, the proposed model exhibits superior performance in fault diagnosis experiments with limited sample sizes. Additional tests with controlled Gaussian noise and cross-load changes further examine the method under more challenging conditions while retaining the known fault classes.

The present robustness analysis remains limited to additive Gaussian noise and load changes in the CWRU data. It uses the fault classes represented during training and does not evaluate previously unseen fault types, sensor drift, different machines, or adaptation with target-condition data. Performance also decreases at 0 dB and under the largest tested load change. These limits should be considered when interpreting industrial applicability.

To overcome these limitations, future research should focus on three directions. One is the development of strategies that can transform noisy or incomplete data into cleaner and more informative representations. Another is the design of adaptive frameworks that can effectively handle completely unseen fault types without requiring labeled samples. Additionally, incorporating advanced learning paradigms such as transfer learning, domain adaptation, or self-supervised representation learning could further enhance cross-domain generalization and scalability. These extensions will not only improve the robustness and flexibility of the proposed method but also advance its potential for deployment in diverse and complex industrial environments.

\section{Declaration of generative AI in scientific writing}

In the course of preparing this manuscript, the author employed ChatGPT to assist with language refinement. All generated content was carefully reviewed and revised by the author, who assumes full responsibility for the final version of the manuscript.

\section*{CRediT authorship contribution statement}

\textbf{Wenjie Liao:} Investigation, Software, Methodology, Conceptualization, Writing--original draft.
\textbf{Like Wu:} Writing--original draft, Software, Conceptualization, Investigation.
\textbf{Shihui Xu:} Writing--review \& editing, Software, Validation.
\textbf{Shigeru Fujimura:} Writing--review \& editing, Validation, Supervision

\section*{Declaration of competing interest}

The authors declare that they have no known competing financial
interests or personal relationships that could have appeared to influence
the work reported in this paper.

\section*{Data availability}

The CWRU bearing dataset can be accessed from
\href{http://csegroups.case.edu/bearingdatacenter/home}{here}.
The PU bearing dataset can be accessed from
\href{https://mb.uni-paderborn.de/kat/forschung/datacenter/bearing-datacenter}{here}.
The Real-Time Air Compressor dataset can be accessed from
\href{http://iitk.ac.in/iil/datasets/}{here}.

\section*{Code availability}
The source code for the proposed CycleML-AC method is publicly available at
\href{https://github.com/jie3040/CycleML-AC}{GitHub}

\bibliographystyle{unsrt}
\bibliography{main}
\end{document}